\documentclass[journal]{IEEEtran}

\usepackage{amsmath,amsfonts}
\usepackage{bm}

\usepackage{algorithm}
\usepackage{algorithmic}

\usepackage{array}
\usepackage{booktabs}
\usepackage{multirow}
\usepackage{makecell}
\usepackage{tabularx}
\usepackage[table,xcdraw]{xcolor}
\usepackage{ragged2e}

\usepackage{graphicx}
\usepackage[caption=false,font=normalsize,labelfont=sf,textfont=sf]{subfig}
\usepackage{float}
\usepackage{stfloats}

\usepackage{cite}
\usepackage{hyperref}
\hypersetup{hidelinks}
\usepackage{cleveref}

\usepackage{textcomp}
\usepackage{url}
\usepackage{verbatim}
\usepackage[normalem]{ulem}
\useunder{\uline}{\ul}{}
\usepackage{enumitem}
\usepackage{pifont}
\usepackage{threeparttable}
\definecolor{lightblue}{RGB}{240,250,255}

\begin{document}

\title{RingMo-World: A World Modeling Framework for Dynamic Remote Sensing Perception, Understanding, Prediction, and Generation}

\author{Yingyan~Hou\IEEEauthorrefmark{2},
    Yi~Jiang\IEEEauthorrefmark{2},
    Wanxuan~Lu\IEEEauthorrefmark{2},
    Liangyu~Xu,
    Yilong~Zhang,
    Chao~Ren,~\IEEEmembership{Member, IEEE},
    Hongfeng~Yu, 
    Yixiao~Wang,~\IEEEmembership{Member, IEEE}, 
    and Xian~Sun$^*$,~\IEEEmembership{Senior Member, IEEE}%




 }
\maketitle

\begin{abstract}

Remote sensing (RS) captures the dynamic world at large spatial scales with fine-grained details, and supports a broad spectrum of tasks spanning perception, understanding, prediction, and generation. However, existing RS foundation models each cover only a subset of these tasks, leaving the cross-task spatiotemporal regularities that connect them largely unmodeled. Moreover, world models developed for natural scenes cannot be directly transferred to RS due to its densely co-existing targets, tightly coupled spatiotemporal interactions, and broad scales ranging from sub-meter to kilometers and from seconds to decades. To address these gaps, we propose RingMo-World, an RS world modeling framework that couples representation learning with generative modeling through two components. The world representation model (WR-Model) integrates a hypergraph correlation module with a spatiotemporally decoupled self-attention design under a Joint Embedding Predictive Architecture, and is pre-trained in two stages to progressively learn spatial structure and joint temporal evolution. The world generation model (WG-Model) injects WR-Model representations into a video generation backbone and routes inputs to three regime-specific LoRA experts that decouple object motion from background changes across distinct dynamic regimes. The two components are trained in stages, with task-specific heads and adapters attached to the shared WR-Model representations. To support training, we further construct a large-scale multi-platform spatiotemporal RS corpus comprising 8.8 million frames with temporal scales spanning from seconds to decades. Experiments on 8 representative RS tasks show competitive performance across the four task families, including a 35.6\% FVD reduction over the strongest baseline on the RS video prediction task. The code is publicly available at https://github.com/AICyberTeam/RingMo-World.
\end{abstract}


\section{Introduction} 
\begin{figure*}
\centering
\includegraphics[width=1\linewidth]{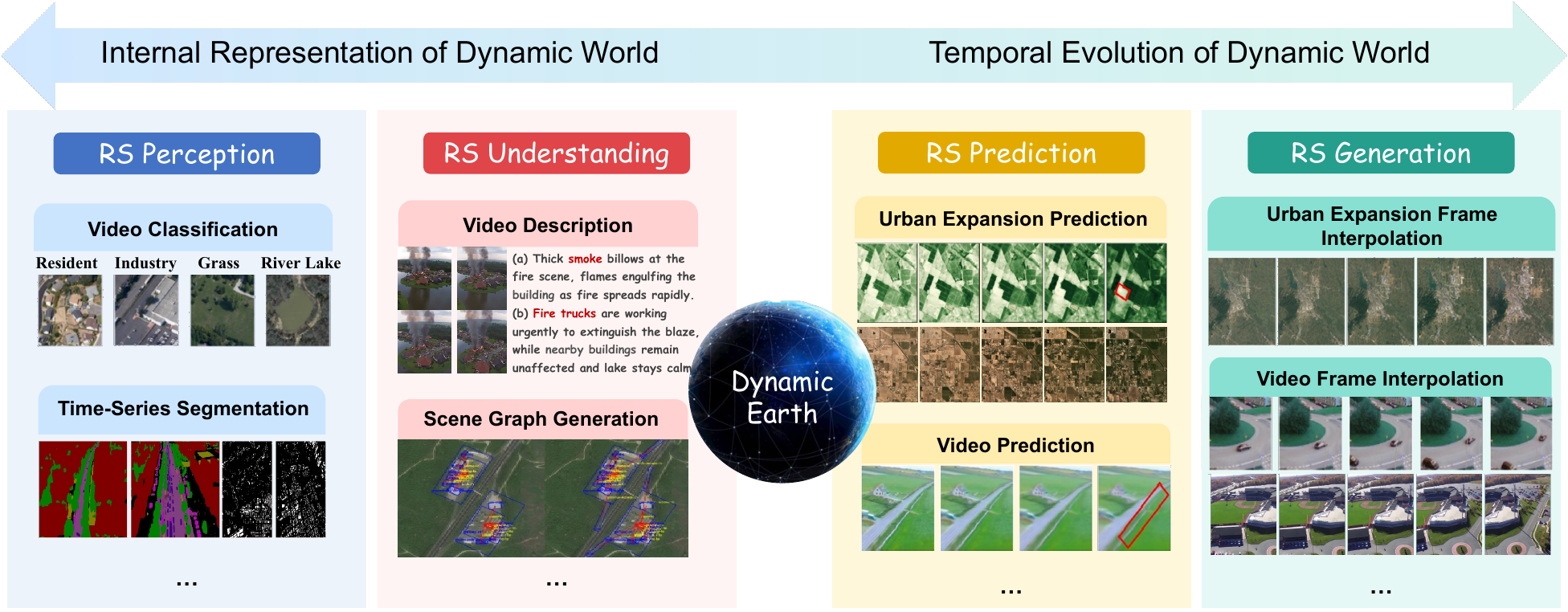}
\caption{The diverse tasks in RS, from static perception to temporal generation, are essential for modeling the dynamic world. The internal representation captures the current interactions and states of the world, while the Temporal Generation simulates its continuous evolution across different time scales. }
\label{fig:tasks}
\end{figure*}

\IEEEPARstart{R}S provides a foundational means of Earth observation, capable of capturing both large-scale regions and fine-grained details. These observations support a wide spectrum of tasks, ranging from low-level perception\cite{sun2022ringmo, wang2022advancing, Hong2023SpectralGPTSR} and semantic understanding\cite{kuckreja2023geochat, HU2025272} to temporal prediction\cite{yao2023ringmo, 10979425} and content generation\cite{yu2024metaearth, liu2025text2earth}, progressing from static observation toward dynamic reasoning, as illustrated in Fig.~\ref{fig:tasks}.

These tasks rely on related spatial and temporal information. Sharing representations across them motivates a framework that connects scene understanding with temporal prediction and generation. Existing RS foundation models typically focus on perception\cite{sun2022ringmo, wang2022advancing, cong2022satmae}, understanding\cite{kuckreja2023geochat, HU2025272}, temporal prediction\cite{yao2023ringmo, 10979425}, or generation\cite{yu2024metaearth, liu2025text2earth}. Their task-specific designs leave the joint use of spatiotemporal representations across these four families underexplored.

World models offer a path toward closing this gap. By learning latent representations of environmental dynamics, world models have shown that perception, understanding, prediction, and generation can be unified within a single framework, with successful applications in autonomous driving\cite{hu2023gaia}, embodied intelligence\cite{wu2023daydreamer}, and digital twins\cite{zheng2026digital}. Their core idea is to encode the state of an environment and simulate its evolution. This aligns with the goal of RS, which observes the current state of the Earth at large spatial scales and seeks to forecast how it evolves over time. This alignment makes world models a natural framework for unifying RS tasks. Among existing world model paradigms, the joint embedding predictive architecture (JEPA)~\cite{assran2023self,tong2022videomaemaskedautoencodersdataefficient} provides a particularly suitable foundation, as it learns predictive representations directly in a latent space, which avoids the blurry outputs that pixel-level objectives produce on RS data with multi-scale spatial structure and long-term temporal evolution.

\begin{figure}
\centering
\includegraphics[width=1\linewidth]{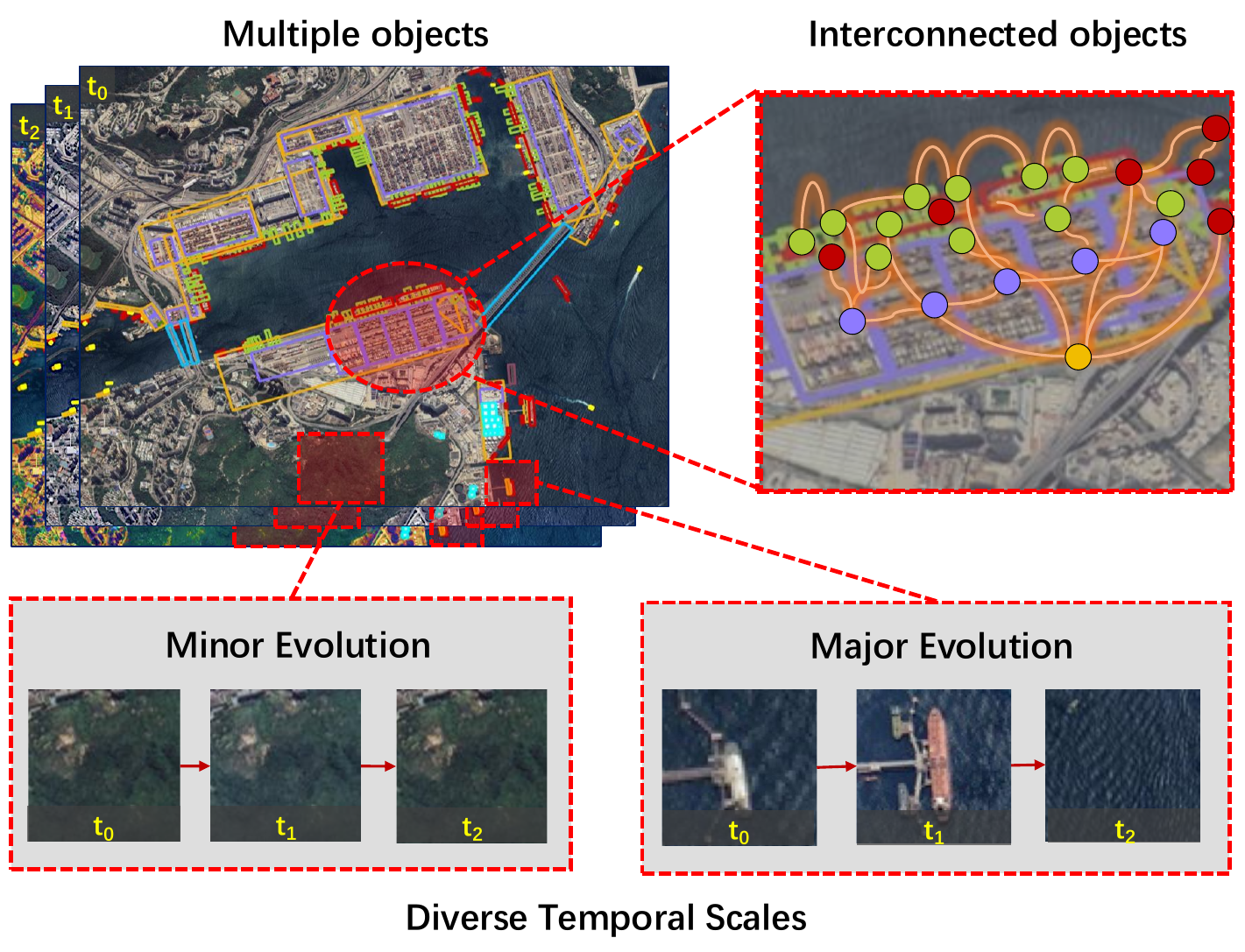}
\caption{Examples of RS data illustrating three core challenges addressed in this work: large numbers of co-existing targets, tightly coupled interactions among them, and temporal evolution that spans diverse scales.}
\label{fig:example}
\end{figure}

Despite this fit, world models trained on natural images cannot be directly transferred to RS. Three gaps stand between the two domains, spanning the object, interaction, and scale levels of modeling. \textbf{First, the modeling targets diverge}~\cite{hu2023gaia,wang2024drivedreamer,wu2023daydreamer}. World models for embodied intelligence, such as those used in robotics and autonomous driving, are typically built around a single agent or a small set of objects of interest. RS scenes, in contrast, often involve large numbers of co-existing targets~\cite{li2020object,waqas2019isaid}, and single-target architectures cannot accommodate this density. \textbf{Second, RS targets are often tightly coupled rather than independent}~\cite{recon1m,he2022multi}. Many RS scenes contain spatially distributed entities such as buildings, vegetation, water bodies, and infrastructure, all of which evolve jointly through spatiotemporal dependencies. Existing world models are designed for sparser environments with simpler interactions, and they fall short of capturing such collective behavior. \textbf{Third, RS data span far broader spatiotemporal scales than natural scenes}~\cite{reed2023scale,manas2021seasonal,toker2022dynamicearthnet}.  Natural-scene data are confined to human-scale environments with limited spatial and temporal extent, while RS observations cover spatial scales from sub-meter to kilometer-wide and temporal scales from seconds to decades (see Fig.~\ref{fig:example}). No existing world model is equipped to handle this range within a single framework. These gaps show that transplanting a natural-scene world model to RS is inadequate.

To address these gaps, we propose \textbf{RingMo-World}, an RS world modeling framework that jointly supports perception, understanding, prediction, and generation. RingMo-World comprises two components. The first is the WR-Model, which encodes the current state of the Earth in a learned latent space through a JEPA-based predictive objective. To address the density and coupling of RS targets, the WR-Model integrates a hypergraph correlation module that captures higher-order interactions among targets beyond pairwise attention, together with a spatiotemporally decoupled self-attention design that supports efficient spatiotemporal modeling. It is pre-trained in two stages, first learning spatial patterns from large-scale RS imagery, and then learning the joint evolution of densely coupled targets from spatiotemporal sequences through progressive multi-modal masked training. The second is the WG-Model, which builds on the WR-Model's representations and injects them as conditioning signals into a video generation backbone. To handle the broad temporal span of RS data, the WG-Model is equipped with three regime-specific LoRA experts that decouple object motion from background changes, separately handling scenes with static objects and static backgrounds, dynamic objects with static backgrounds, and dynamic objects with dynamic backgrounds, thereby covering temporal scales from seconds to decades. Together, the two components couple current-state representation with future-state simulation, supporting the full spectrum of RS tasks within a single framework. RingMo-World shares WR-Model representations across task-specific heads and adapters. The representation and generation components are trained in separate stages.

The contributions of this article are summarized as follows:
\begin{enumerate}
\item We propose RingMo-World, an RS world modeling framework that unifies four task families previously addressed in isolation. By chaining a representation component with a generation component, it is validated on 8 representative tasks across these families, achieving competitive performance, including a 35.6\% FVD reduction over the strongest baseline on the RS video prediction task.
\item The WR-Model is designed to integrate a hypergraph correlation module with a spatiotemporally decoupled self-attention design under a JEPA. The hypergraph module captures higher-order interactions among densely co-existing RS targets, while the two-stage pre-training paradigm progressively learns spatial structure from large-scale imagery and joint temporal evolution from spatiotemporal sequences.
\item The WG-Model is proposed to handle the broad temporal span of RS data. By injecting WR-Model representations as conditioning signals into a video generation backbone and routing inputs to one of three regime-specific LoRA experts that decouple object motion from background changes, the WG-Model handles scenes with diverse target-background dynamics within a single framework, covering temporal scales from seconds to decades.
\item We construct a large-scale multi-platform RS corpus comprising 8.8 million spatiotemporal frames drawn from satellite videos, UAV video streams, and multi-temporal image sequences, with temporal scales spanning from seconds to decades. The corpus is processed through a unified pipeline that preserves sensor-specific imaging characteristics and supports self-supervised pre-training without manual annotation.
\end{enumerate}

\section{Related Work}
\subsection{RS Foundation Models}
Recent advances in self-supervised learning \cite{he2020momentum,chen2020improved,he2022masked} have driven the development of RS Foundation Models (RSFMs) \cite{guo2023skysense,cong2022satmae,wang2022advancing,sun2022ringmo,liu2024remoteclip}, which exploit large volumes of unlabeled RS imagery to learn generic representations. Existing RSFMs predominantly fall into two paradigms: masked image modeling (MIM) and contrastive learning (CL).

MIM-based RSFMs reconstruct masked patches to capture spatial structure and have been adapted to the scale variation and dense target distribution typical of RS imagery. RVSA \cite{wang2022advancing} introduces a rotation-variable-size window attention mechanism on top of a vision transformer (ViT) backbone to efficiently process large-scale, arbitrarily oriented objects in RS images, achieving strong detection performance with reduced computational cost. RingMo \cite{sun2022ringmo} further incorporates RS-specific imaging properties and dense-target characteristics, generalizing well across scene classification, change detection, and other downstream tasks. SatMAE \cite{cong2022satmae} extends masked autoencoders to time-series and multispectral satellite imagery, improving transfer learning across diverse RS tasks. More recent efforts push MIM toward richer modalities and viewing geometries. SpectralGPT \cite{Hong2023SpectralGPTSR} introduces a 3D generative pre-trained transformer that performs spectrum-aware reconstruction over multispectral cubes, addressing the spectral coupling specific to RS data. RingMo-Aerial \cite{RingMo-Aerial} adapts the RingMo paradigm to oblique aerial imagery via a frequency-enhanced attention mechanism and an affine-transformation contrastive scheme, addressing the perspective distortions absent in nadir satellite views. CL-based RSFMs, on the other hand, learn invariant representations by contrasting positive and negative views. GASSL \cite{ayush2021geography} leverages geographic priors to construct contrastive pairs, while SeCo \cite{manas2021seasonal} exploits seasonal variations within the same location to mine temporal supervision signals. SkySense V2 \cite{Zhang_2025_ICCV} unifies optical, multi-spectral, and SAR modalities under a single transformer backbone with adaptive patch merging and modality-aware experts, and SkySense++ \cite{wu2025skysenseplusplus} further introduces semantic-enhanced multi-modal pre-training over 27 million RS images for stronger few-shot generalization. RingMoE \cite{RingMoE} scales multi-modal RS pre-training to a hierarchical mixture-of-modality experts with physics-informed self-supervised objectives, supporting unified interpretation across optical, multi-spectral, and SAR data.

While these RSFMs have substantially improved feature learning for RS, they remain primarily oriented toward perception tasks. They neither model the temporal evolution of dynamic scenes nor support generative tasks, leaving room for a framework that jointly addresses perception, understanding, prediction, and generation~\cite{zhang2024urban}.

\subsection{RS Generative Foundation Models}
Visual generative foundation models have advanced rapidly in computer vision, producing high-fidelity visual content while comprehending the underlying semantics of images. The four mainstream paradigms are generative adversarial networks (GANs) \cite{goodfellow2014generative}, variational autoencoders (VAEs) \cite{kingma2013auto}, autoregressive models \cite{van2016pixel}, and diffusion models \cite{ho2020denoising}. Diffusion-based architectures have become the dominant choice, avoiding both the training instability of GANs and the blurry outputs of VAEs, and recent research has largely converged on this paradigm.

In the RS domain, generative foundation models have so far focused on the spatial dimension. Representative works such as DiffusionSat \cite{khanna2023diffusionsat}, RSFSG-Diff \cite{yuan2023efficient}, and MetaEarth \cite{yu2024metaearth} address text-to-image and image-to-image generation, producing high-quality static RS imagery. Text2Earth \cite{liu2025text2earth} couples a global-scale dataset with a text-driven foundation model, further advancing controllable RS image synthesis. The temporal dimension, however, remains largely unexplored: efforts so far focus on deterministic forecasting~\cite{Themeda}, while text-to-video, image-to-video, and video-to-video generation are still open problems for RS. Directly applying general-purpose video generators such as Sora \cite{openai2024creating} and Kling to RS data yields unsatisfactory results, as these models fail to capture the distinct spatiotemporal patterns of geographic scenes, which differ substantially from those of natural scenes. This motivates a specialized RS video generator that explicitly accounts for the dynamics of objects and environments in RS scenes, which is one of the central goals of this work.

\subsection{World Models}
World models have regained traction in deep learning research, driven by breakthroughs in multimodal large models such as the GPT series and video generation models such as Sora \cite{openai2024creating}. The modern formulation was popularized by Ha and Schmidhuber \cite{ha2018world}, who proposed encoding environmental observations into a latent space and learning a dynamics model within it for agent planning. LeCun \cite{lecun2022path} later argued that world models should explicitly support prediction and extrapolation of future states, serving as a foundation for decision-making. Building on this idea, JEPA \cite{assran2023self} provides a practical implementation route by learning predictive representations directly in a latent space.

Recent world models have been instantiated across multiple domains. In autonomous driving, GAIA-1 \cite{hu2023gaia} and DriveDreamer \cite{wang2024drivedreamer} simulate future driving scenes conditioned on actions and text. In embodied intelligence, Genie \cite{bruce2024genie} learns interactive environments from unlabeled videos. In general video generation, diffusion transformer (DiT)-based models such as Sora demonstrate strong capabilities in synthesizing temporally consistent and physically plausible videos from text prompts, first frames, or start--end frame pairs.

Despite this rapid progress, existing world models are predominantly designed for natural scenes with a small set of objects, and none is tailored to RS data, where targets are dense and tightly coupled across scales. As a result, they cannot be directly transferred to RS tasks. The framework proposed in this paper extends the world-model paradigm to RS.
\section{Methodology} 
\subsection{Overview}

RingMo-World connects data construction, pre-training, and downstream use in four stages. We first assemble a multi-platform RS corpus through a unified preprocessing pipeline and split it into a static subset of 8 million images and a spatiotemporal subset of 58{,}014 sequences, since the two are available in very different quantities. Driven by this asymmetry, the WR-Model is pre-trained in two stages: it first learns spatial structure from the abundant static imagery with the temporal attention bypassed, and then learns temporal evolution from the spatiotemporal subset with the spatial layers frozen, updating only the temporal attention, the hypergraph correlation module, and the predictor. The resulting representations serve as a shared backbone for the perception and understanding tasks, each of which attaches a lightweight head or adapter. For prediction and generation, the WG-Model injects the same representations as conditioning signals into a frozen video generation backbone and routes each input to one of three regime-specific LoRA experts according to object and background dynamics. These stages are trained in sequence.

The RingMo-World framework consists of two components, the WR-Model and the WG-Model, which together support both representation and generation of spatiotemporal patterns in RS data.

The WR-Model is the representation backbone of the framework. It is pre-trained on large-scale spatiotemporal RS data through a JEPA-based predictive objective, and adopts a spatiotemporally decoupled self-attention design to handle long spatiotemporal sequences efficiently. A hypergraph correlation module further captures group-level higher-order interactions among densely co-existing RS targets. The resulting latent representations serve as a shared backbone for various downstream tasks.

The WG-Model builds on the WR-Model's representations to handle temporal prediction and generation. It builds upon a general video generation backbone, into which WR-Model features are injected as conditioning signals to inherit the spatiotemporal knowledge learned by the WR-Model. To handle the broad temporal span of RS data, the WG-Model further employs three regime-specific LoRA experts that decouple object motion from background changes, separately handling scenes with static objects and static backgrounds, dynamic objects with static backgrounds, and dynamic objects with dynamic backgrounds.

Together, the two components couple current-state representation with future-state simulation, supporting perception, understanding, prediction, and generation through a shared spatiotemporal backbone.

\subsection{WR-Model}
The WR-Model captures latent representations from RS data that can be transferred across downstream tasks. Three components form the basis of its design: a predictive self-supervised objective in latent space, a spatiotemporally decoupled self-attention design that supports efficient long-sequence modeling, and a hypergraph correlation module that captures higher-order interactions among densely co-existing RS targets. To exploit the asymmetric availability of static and spatiotemporal RS data, the WR-Model is pre-trained in two stages, first learning spatial structure from large-scale RS imagery and then learning temporal evolution from spatiotemporal sequences.

\subsubsection{World Representation Model Design}
\label{sec:wr_design}

\mbox{}\par

\textbf{Latent-space predictive objective.}
Reconstructing RS data at the pixel level forces the model to spend capacity on low-level appearance that is inherently hard to predict, producing blurry outputs that capture local texture but miss global semantics. The problem is amplified in RS, where spatial structure and long-term temporal evolution span multiple scales. We therefore adopt a JEPA-style predictive objective that operates entirely in a learned latent space, shifting the learning target from low-level appearance to compact representations that capture global semantic structure.

Two encoders produce representations $\mathbf{Z}_X = \mathcal{E}_\theta(\mathbf{X})$ and $\mathbf{Z}_Y = \bar{\mathcal{E}}_\theta(\mathbf{Y})$ for the input and target data, where $\bar{\mathcal{E}}_\theta$ is an exponential moving average of $\mathcal{E}_\theta$. A predictor $\mathcal{P}_\phi$ then estimates the target representation from $\mathbf{Z}_X$ conditioned on a transformation indicator $\Delta \mathbf{y}$. The training objective minimizes the discrepancy between predicted and target representations:
\begin{equation}
\label{eq:jepa}
\min_{\theta, \phi} \left\| \mathcal{P}_\phi(\mathbf{Z}_X, \Delta \mathbf{y}) - \text{sg}(\mathbf{Z}_Y) \right\|_1,
\end{equation}
where $\text{sg}(\cdot)$ denotes the stop-gradient operation that prevents gradients from flowing into the target branch.

\begin{figure}[!t]
\centering
\includegraphics[width=0.77\linewidth]{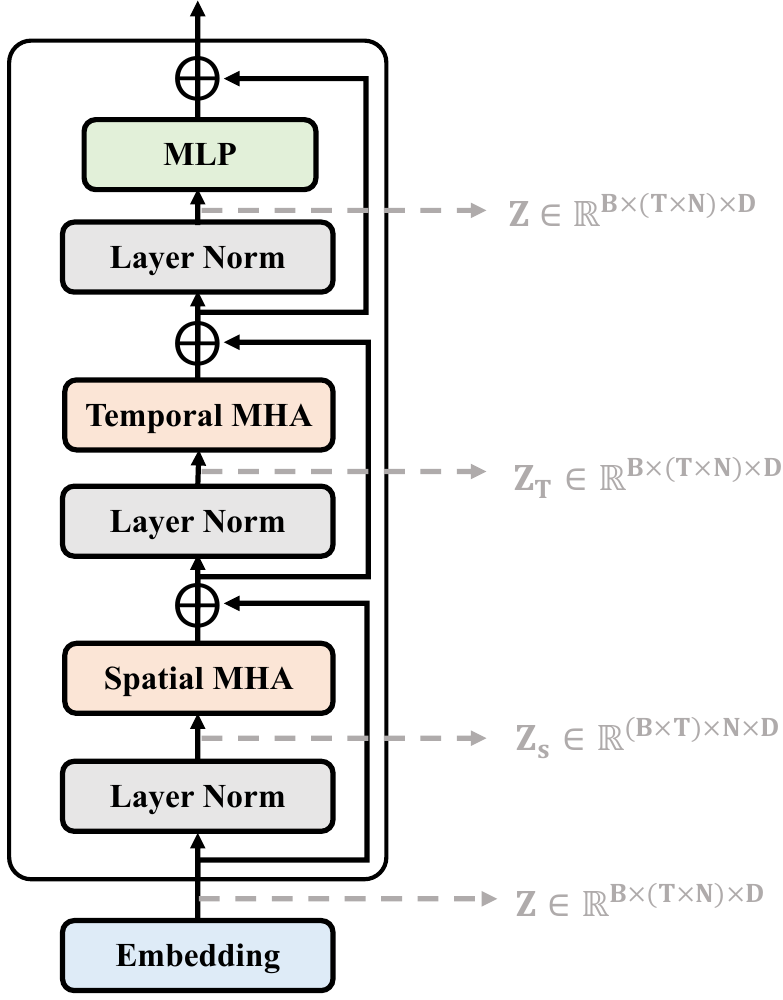}
\caption{A transformer block of the WR-Model encoder with spatiotemporally decoupled self-attention. Spatial and temporal multi-head attention are factorized into separate stages, each followed by an MLP with residual connections.}
\label{fig:stattention}
\end{figure}

\textbf{Spatiotemporally decoupled self-attention.}\quad
Modeling spatiotemporal RS data with vanilla full self-attention is computationally expensive, as the attention complexity grows quadratically with the joint spatiotemporal token length. We therefore introduce a spatiotemporally decoupled self-attention design, illustrated in Fig.~\ref{fig:stattention}, that factorizes attention into separate spatial and temporal stages. This factorization reduces computational cost while preserving the ability to capture both intra-frame structure and inter-frame dynamics.

The input is first projected by an embedding layer into $\mathbf{Z}_0 \in \mathbb{R}^{B \times (T \times N) \times D}$, where $B$, $T$, $N$, and $D$ denote the batch size, the number of temporal steps, the number of spatial tokens per frame, and the feature dimension. This representation is then passed through $L$ stacked transformer blocks. Within each block, layer-normalized features are processed in turn by a spatial MHA module, a temporal MHA module, and an MLP, with residual connections applied at each step. Formally, the transformations at layer $l$ are:
\begin{align}
\mathbf{Z}_s^l &= \mathbf{Z}^{l-1} + \text{MHA}_S(\text{LN}(\mathbf{Z}^{l-1})), \\
\mathbf{Z}_t^l &= \mathbf{Z}_s^l + \text{MHA}_T(\text{LN}(\mathbf{Z}_s^l)), \\
\mathbf{Z}^l &= \mathbf{Z}_t^l + \text{MLP}(\text{LN}(\mathbf{Z}_t^l)),
\end{align}
where $\text{LN}$ denotes layer normalization. Decoupled self-attention is used only within the encoder; the predictor retains standard self-attention, as it operates on a much shorter token sequence where decoupling brings no benefit.

\textbf{Hypergraph correlation module.}\quad
Decoupled self-attention captures pairwise spatial and temporal interactions within each block, but RS time-series data often exhibit higher-order dependencies among multiple co-existing targets that evolve jointly over time. A purely pairwise attention mechanism has no explicit operation for aggregating a group of jointly evolving targets; it can only approximate such group-level interactions by composing many pairwise terms, which requires depth and leaves group membership implicit. To model these dependencies more directly, we append a hypergraph correlation module on top of the encoder output, where tokens are treated as nodes and higher-order relationships are encoded as hyperedges.

The hypergraph is constructed by computing pairwise similarity between tokens $\mathbf{v}_i$ and $\mathbf{v}_j$:
\begin{equation}
S_{ij} = \exp\left(-\frac{\|\mathbf{v}_i - \mathbf{v}_j\|^2}{\tau}\right),
\end{equation}
where $\tau$ is a learnable temperature parameter. A KNN search then identifies the $K$ nearest neighbors of each token, forming the hypergraph $\mathcal{G} = (\mathcal{V}, \mathcal{E})$ in which $\mathcal{V}$ collects all the tokens as nodes and $\mathcal{E}$ collects hyperedges that connect groups of related nodes.

Information propagation within the hypergraph follows the hypergraph convolution scheme of HGNN+~\cite{9795251}:
\begin{equation}
\mathbf{X}' = \sigma \left( \mathbf{D}_v^{-1} \mathbf{H} \mathbf{W}_e \mathbf{D}_e^{-1} \mathbf{H}^\top \mathbf{X} \mathbf{\Theta} \right),
\end{equation}
where $\mathbf{X}$ is the input feature matrix, $\mathbf{H}$ is the incidence matrix of the hypergraph, $\mathbf{W}_e$ is the hyperedge weight matrix, $\mathbf{D}_v$ and $\mathbf{D}_e$ are diagonal degree matrices that normalize the propagation across nodes and hyperedges, $\mathbf{\Theta}$ is a learnable weight matrix, and $\sigma(\cdot)$ is a nonlinear activation. The updated features encode group-level co-evolution patterns that pairwise attention misses.

\subsubsection{Pre-training of the WR-Model}
\label{sec:pretraining}

\mbox{}\par

\textbf{Progressive multi-modal masking.}\quad We adopt a progressive multi-modal masking strategy in which progressive masking schedules the difficulty of the prediction task over training and multi-modal masking diversifies the prediction objectives.

Progressive masking is applied in both pre-training stages. Early in training, a lower masking ratio $m(t)$ provides richer context; as training proceeds, the masking ratio increases to raise task difficulty:
\begin{equation}
  m(t) = m_{\min} + (m_{\max} - m_{\min}) \cdot \left( \frac{t}{T_{\max}} \right)^p,
\end{equation}
where $T_{\max}$ is the total number of training steps, $m_{\text{min}}$ and $m_{\text{max}}$ are the minimum and maximum masking ratios, and $p$ controls the progression rate.

Multi-modal masking is introduced in the second pre-training stage to diversify the spatiotemporal prediction objectives. Three complementary modes are defined and uniformly sampled at each training step. Tube-wise masking masks spatially contiguous regions across all frames, encouraging reconstruction of missing spatial details from temporal context. Causal masking masks future frames while keeping past frames visible, requiring the model to infer future dynamics from historical observations. Intermediate-frame masking masks selected intermediate frames, requiring the model to interpolate missing content from surrounding frames. The three modes target complementary aspects of spatiotemporal reasoning: spatial reconstruction, future prediction, and frame interpolation, jointly preparing the representation for the downstream task families covered by the WG-Model.

\begin{figure}[!t]
\centering
\includegraphics[width=1\linewidth]{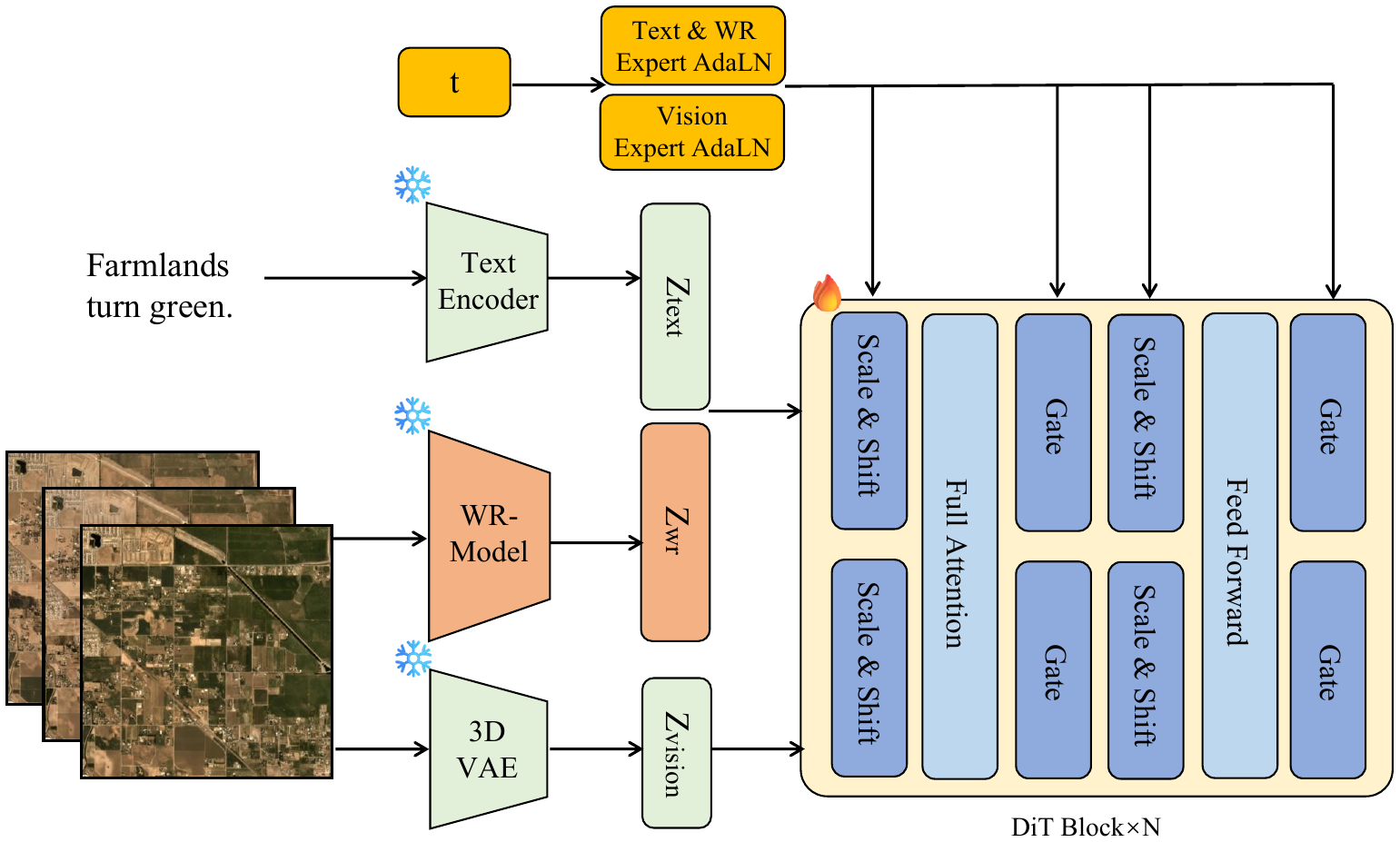}
\caption{Overall architecture of the WG-Model, built upon a frozen CogVideoX backbone with LoRA adapters and an additional AdaLN branch for $\mathbf{Z}_{\text{wr}}$ conditioning.}
\label{fig:visualgenerative}
\end{figure}

\textbf{Two-stage pre-training.}\quad
Pre-training a world representation model demands large-scale data, yet RS spatiotemporal sequences are far scarcer than static imagery. To exploit this asymmetry, we adopt a two-stage strategy that first uses abundant imagery for spatial learning and then turns to limited spatiotemporal data for temporal learning.

In the first stage, the model is trained on large-scale RS images and video keyframes to acquire spatial perception. The temporal MHA modules are bypassed via residual connections so that learning is driven entirely by intra-frame spatial structure, and progressive tube-wise masking is applied to encourage the reconstruction of spatial details.

In the second stage, the spatial self-attention and MLP layers are frozen, and only the temporal self-attention, the hypergraph correlation module, and the predictor are updated. This preserves the spatial representations learned in the first stage while focusing model capacity on temporal reasoning. Progressive multi-modal masking is applied throughout the stage, so that the model learns to handle future-frame prediction, intermediate-frame interpolation, and spatial reconstruction within a unified objective. This design lets abundant static imagery bear the brunt of representation learning, leaving the limited spatiotemporal data to focus on temporal evolution.

\begin{figure}[!t]
\centering
\includegraphics[width=1\linewidth]{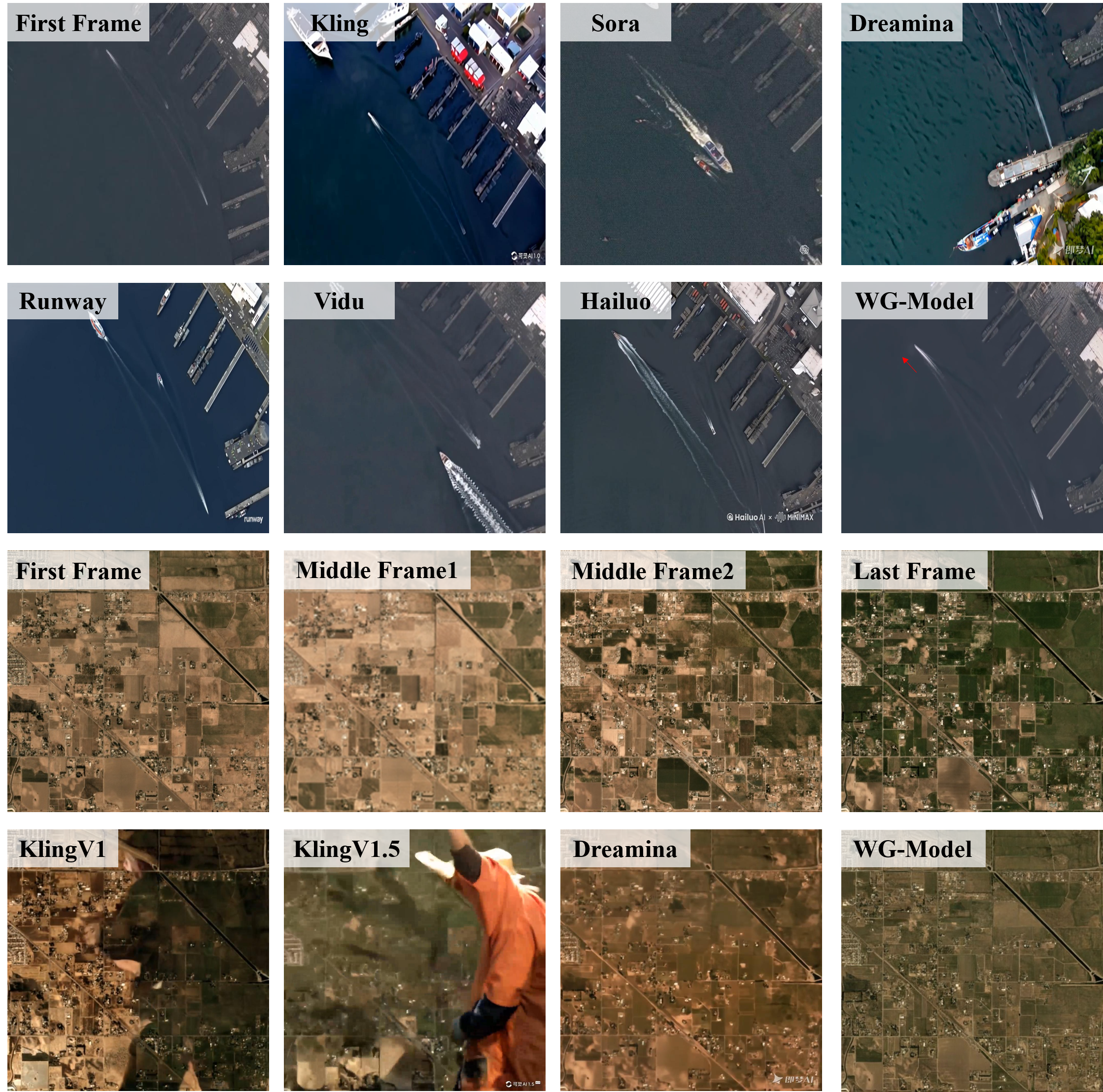}
\caption{Failure modes of general-purpose video generators on RS data. Top row: single-frame prediction; bottom row: frame interpolation. General-purpose generators (Kling, Sora, Dreamina, Runway, Vidu, Hailuo) exhibit drifting viewpoints, disappearing targets, and ghosting artifacts, while RingMo-World remains stable relative to the input frames.}
\label{fig:compare}
\end{figure}

\begin{figure*}[htbp]
\centering
\includegraphics[width=0.8\linewidth]{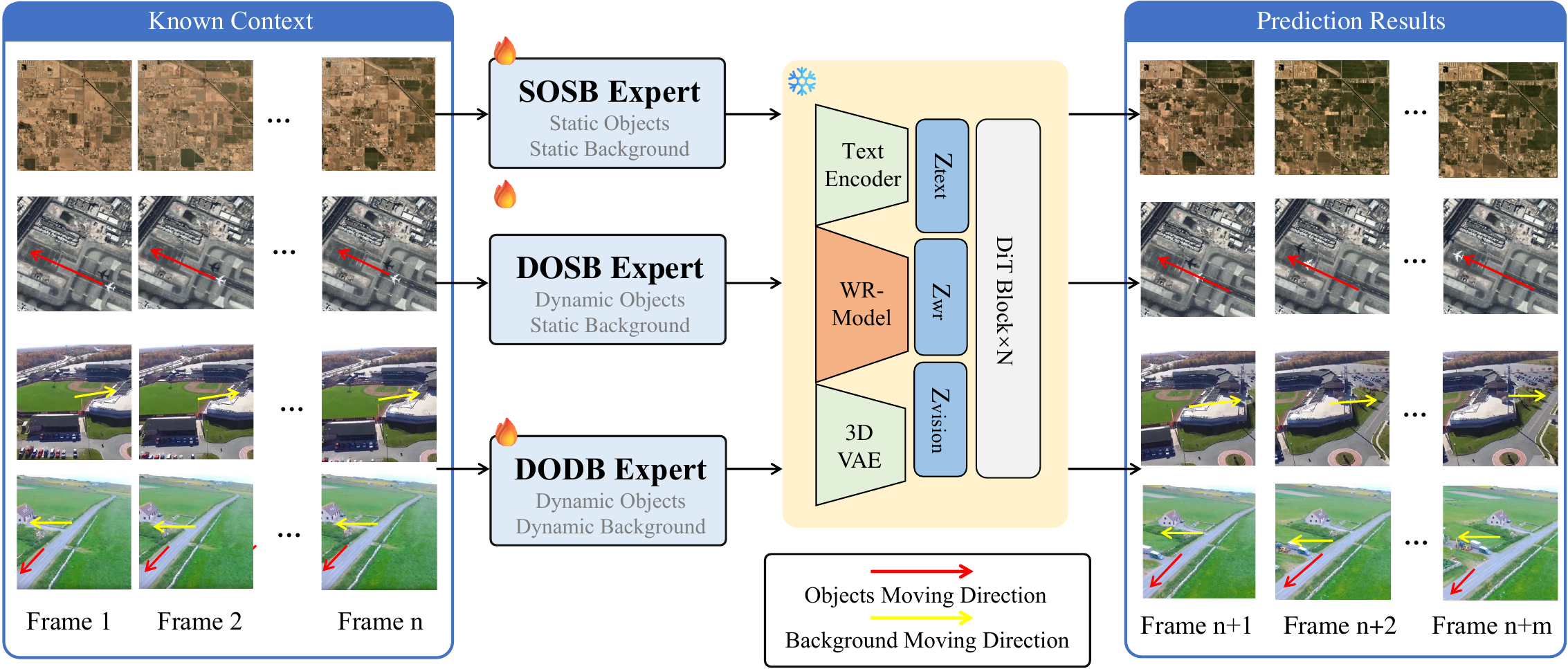}
\caption{Object–background decoupled generation framework for RS video frame prediction. Given n known frames, the model routes inputs to one of three regime-specific LoRA experts (SOSB, DOSB, DODB) and predicts the next m frames, modeling foreground targets and background separately.}
\label{fig:lora2}
\end{figure*}

\subsection{WG-Model}
The WG-Model handles temporal prediction and generation in RingMo-World. It adapts a video generation backbone to RS through two designs: a feature-conditioning pathway that injects WR-Model representations into the generator, and a set of regime-specific LoRA experts that separately model RS dynamics under different combinations of object and background motion.

\subsubsection{World Generation Model Design}
\label{sec:wg_design}

\mbox{}\par

\textbf{Overall architecture and feature conditioning.}\quad
The WG-Model is built upon CogVideoX~\cite{yang2024cogvideox} as its video generation backbone, whose architecture is shown in Fig.~\ref{fig:visualgenerative}. The backbone is a stack of DiT blocks operating on three streams of latent tokens. The input video is encoded by a frozen 3D VAE into visual tokens $\mathbf{Z}_{\text{vision}}$, the text prompt is encoded by a frozen text encoder into $\mathbf{Z}_{\text{text}}$, and the WR-Model encoder produces representation tokens $\mathbf{Z}_{\text{wr}}$ that carry RS-specific spatiotemporal priors. To adapt the backbone to RS without retraining its weights, the entire backbone is kept frozen, and RS-specific knowledge is injected through two pathways: lightweight LoRA adapters within the DiT blocks, and a dedicated AdaLN branch that conditions the network jointly on $\mathbf{Z}_{\text{text}}$ and $\mathbf{Z}_{\text{wr}}$, separate from the AdaLN branch handling $\mathbf{Z}_{\text{vision}}$. In this way, the WG-Model inherits the spatiotemporal knowledge captured by the WR-Model while preserving the generative capacity of the backbone.

\begin{figure*}
\centering
\includegraphics[width=0.8\linewidth]{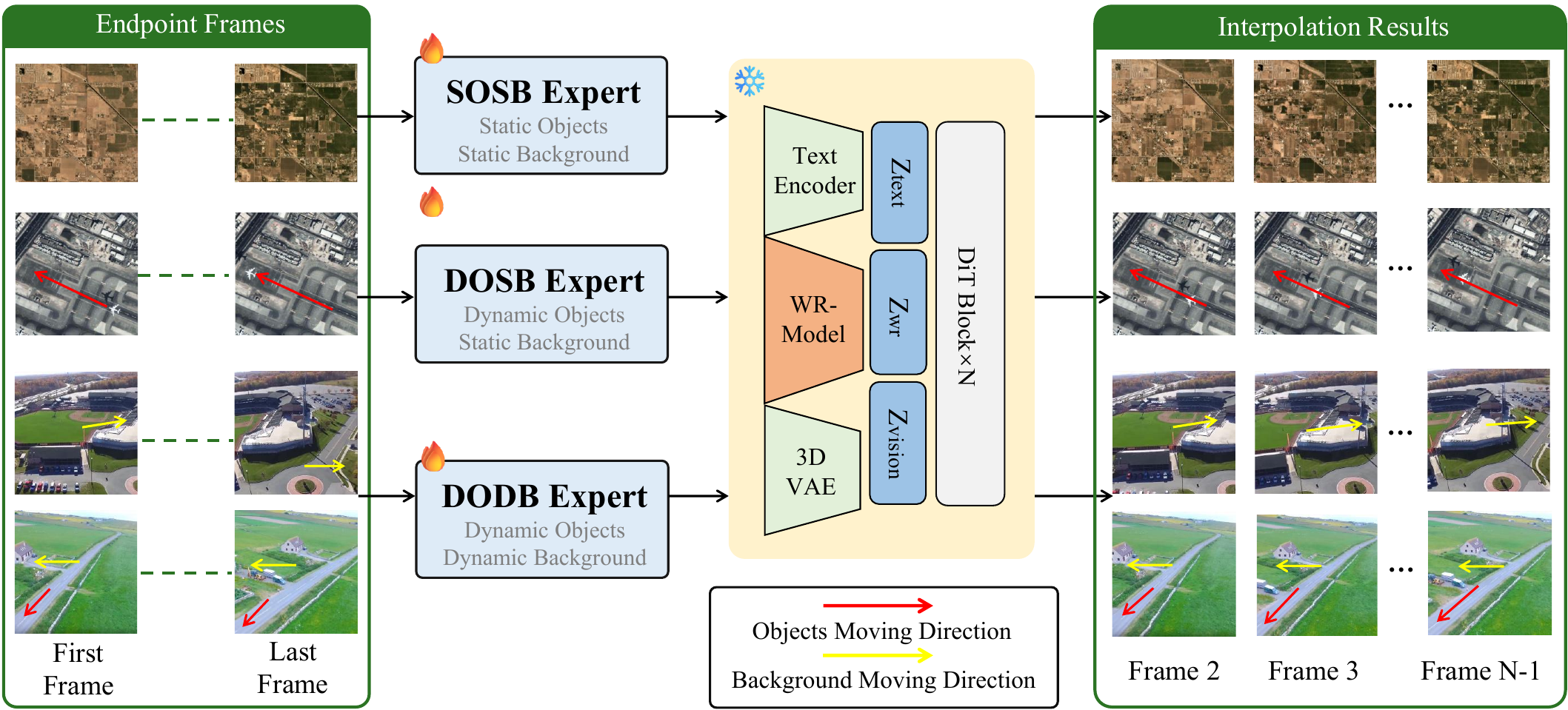}
\caption{Object–background decoupled generation framework for RS video frame interpolation. Given the first and last frames of an $N$-frame sequence, the model routes inputs to one of three regime-specific LoRA experts (SOSB, DOSB, DODB) and interpolates frames 2 through $N$-1, modeling foreground targets and background separately.}
\label{fig:lora1}
\end{figure*}

\textbf{Object-background decoupled generation.}\quad
A core challenge in RS video generation is that object motion and background evolution often unfold at very different temporal scales: target tracking happens over seconds, while urban expansion or land-cover change unfolds over years. Coupling them within a single generative pathway, as natural-scene generators do, leads to drifting viewpoints, disappearing targets, and ghosting artifacts when applied to RS data, as illustrated in Fig.~\ref{fig:compare}. We therefore design an object–background decoupled generation method, illustrated in Fig.~\ref{fig:lora2} and~\ref{fig:lora1}, that explicitly separates target dynamics from background dynamics.

A video frame $V_t$ at time $t$ is decomposed into a background layer $B_t$ and a target layer $O_t$:
\begin{equation}
\label{eq:frame_decomp}
V_t = B_t \odot (1 - M_t) + O_t \odot M_t,
\end{equation}
where $M_t \in [0, 1]$ is the target mask and $\odot$ denotes element-wise multiplication. Background motion is then modeled through an optical flow field $F_t$ via a flow-based warping operation $\mathcal{W}$:
\begin{equation}
\label{eq:bg_warp}
B_t = \mathcal{W}(B_{t-1}, F_t).
\end{equation}
Target motion is explicitly modeled through a spatial position encoding $P_t$ and a motion state $S_t$ that describes velocity and acceleration:
\begin{equation}
\label{eq:obj_gen}
O_t = G(z, P_t, S_t),
\end{equation}
where $G$ is the target generation network and $z$ is a random noise vector. The motion trajectory then follows a state-transition process:
\begin{equation}
\label{eq:state_trans}
S_t = f(S_{t-1}) + \epsilon_t,
\end{equation}
where $f$ is the state-transition function and $\epsilon_t$ is a random perturbation. Different RS scenes typically activate different combinations of these dynamics: in some scenes both layers remain in place, in others only the target moves, and in still others both layers are displaced.

\textbf{Displacement versus appearance change.}\quad We use ``static'' to mean the absence of relative displacement between the camera and the scene, and not the absence of visual change. Two axes are kept separate. The first is image-plane displacement, which is what the optical-flow field $F_t$ and the motion index below measure; it is modeled by the warping operator in Equation~\eqref{eq:bg_warp} and by the motion state in Equation~\eqref{eq:state_trans}. The second is appearance change, such as seasonal variation, land-cover conversion or urban expansion, which alters the content of a layer without moving it; it is produced by the generative pathway from the WR-Model representation rather than by warping. A fixed-viewpoint satellite time series therefore remains a static-object--static-background scene even when the city beneath it grows substantially, because neither layer is displaced relative to the camera.

To handle these regimes, we design three LoRA experts that share the same frozen backbone, each specializing in one combination of the two displacement axes:
\begin{itemize}
    \item The static-object--static-background (SOSB) expert handles scenes in which neither the target nor the background is displaced relative to the camera, so that Equations~\eqref{eq:bg_warp} and~\eqref{eq:state_trans} reduce to identity transformations. Long-horizon appearance change, such as urban expansion in a fixed-viewpoint sequence, is carried by the generative pathway.
    \item The dynamic-object--static-background (DOSB) expert handles scenes in which targets undergo short-horizon displacement while the background stays in place, with Equation~\eqref{eq:state_trans} driving target dynamics while $F_t \approx \mathbf{0}$.
    \item The dynamic-object--dynamic-background (DODB) expert handles scenes in which both the target and the background are displaced relative to the camera, covering moving-platform acquisition and long-horizon environmental change.
\end{itemize}
Each expert is designed as a dedicated LoRA adapter that operates on the frozen backbone and is conditioned on WR-Model features, so that the three experts share the same generative backbone and the same spatiotemporal prior, while specializing in the dynamic regime they are routed to. Because the target and the background are observed through the same camera, a fixed camera that leaves the target in place also leaves the background in place, so the remaining combination of a stationary target over a displaced background is only reachable with a target-tracking camera; as this acquisition mode is not used in our data, the three experts cover the displacement regimes that occur here.

\textbf{Implementation scope.}\quad Equations~\eqref{eq:frame_decomp}--\eqref{eq:state_trans} describe object and background dynamics conceptually. The paragraph below maps each term to the operation that realizes it.

\textbf{Execution pipeline.}\quad Data preparation produces the mask $M_t$ and the flow $F_t$ described below. At training time, the mean flow magnitude inside and outside the mask is normalized to two motion indices: for UAV clips, thresholding these indices assigns the regime, and satellite sequences use the source-based assignment described in Section~\ref{sec:implementation}. The regime selects one LoRA adapter for each forward pass. WR-Model features condition the generator, and the dominant flow direction is included in the text prompt.

\textbf{Realization of each term.}\quad $V_t$ is the input frame read directly from the curated clip. $M_t$ and $F_t$ are computed offline and stored with each clip: the mask is taken from the tracking or interpolation annotations that accompany the source data and rasterized per frame, and $F_t$ is a dense Farneback flow (OpenCV; four pyramid levels, $21\times21$ window, five iterations, polynomial neighbourhood size 5, $\sigma=1.2$) estimated between consecutive frames and used identically for all regimes. The motion index is the mean $|F_t|$ inside and outside $M_t$, divided by a 10-pixel reference and clipped to $[0,1]$, thresholded at $0.7$ to give the regime label. The remaining symbols are defined operationally rather than as separate network modules: $B_t$ and $O_t$ name the two motion regimes that the index separates, $\mathcal{W}$ denotes the image-plane displacement that the flow already measures, and $P_t$ and $S_t$ are carried by the conditioned generator and by the motion direction written into the prompt. $G$ is the frozen diffusion backbone, adapted by the selected LoRA expert and conditioned on the WR-Model features; $f$ and $\epsilon_t$ denote the temporal dynamics that $G$ learns and the noise of the sampler.

\subsubsection{Training of the WG-Model}

The backbone is kept frozen throughout fine-tuning. Only the expert-specific LoRA adapters and the WR-Model feature-conditioning modules are updated. Routing is operational: for each sample we estimate the optical-flow field between consecutive frames and compute a motion index that averages the flow magnitude inside the target mask and outside it, each normalized to $[0,1]$; the sample is then assigned to the regime induced by these two indices against a fixed threshold. The same criterion is applied at inference: the motion index is computed from the available input frames and the matching expert is selected, without any learned gating network. At inference, the target region is supplied with the task input: it is the tracked target for the video tasks and the interpolated region for the frame-interpolation task, rasterized with the same procedure as in data preparation. To support the decoupled training of the three experts, we curate dedicated datasets for each regime according to its motion characteristics, and each expert is trained only on data matching its target and background regime. The specific data sources, motion-based sample filtering, and training hyperparameters are described in Section~\ref{sec:implementation}.

\section{Dataset}
\label{sec:data}

To support world-model pre-training over the broad spatiotemporal range of RS data, we assemble a large-scale multi-platform RS corpus comprising 8.8 million spatiotemporal frames drawn from satellite videos, UAV video streams, and multi-temporal image sequences, complemented by 8 million static RS images for spatial pre-training. The temporal scales of the corpus span from seconds (UAV video) to decades (multi-temporal satellite sequences), covering the range required by the four task families considered in this work. The corpus is processed through a unified pipeline that standardizes format and resolution while preserving sensor-specific imaging characteristics, and supports self-supervised training without manual annotation.

\subsection{Dataset Collection and Preprocessing}
The corpus is organized into two categories: spatiotemporal data, including videos and temporal image sequences, and static data, consisting of single-frame RS images. Each category is processed through a tailored preprocessing pipeline to standardize format and resolution. Table~\ref{tab:dataset} summarizes the spatiotemporal datasets used.

\textbf{Spatiotemporal data.}\quad
Raw videos and temporal image sequences from different sources differ substantially in format, sequence length, and spatial resolution. We first unify the storage format by converting all videos to \texttt{.mp4} and all temporal image sequences to \texttt{.png}. Each frame is then center-cropped to 448$\times$448 to standardize the spatial dimension while preserving key content. To increase data diversity along the temporal dimension and reduce redundancy, we further segment long videos into shorter clips. PySceneDetect is used to detect scene transitions and FFmpeg is used to segment videos at these transitions. Clips longer than 10 seconds are recursively split, and any clip or source sequence shorter than 3 seconds is flagged and recorded in the per-clip manifest, so that the temporal filter remains auditable. This ensures temporal coherence and a manageable clip length for model training.

\textbf{Static data.}\quad
Static RS images undergo a much simpler pipeline. Each image is center-cropped to 448$\times$448 to match the spatial specification used for spatiotemporal data, with no temporal processing.

\begin{table*}[htbp]
\centering
\renewcommand{\arraystretch}{1.15}
\caption{Statistics of the spatiotemporal datasets used for pre-training.}
\label{tab:dataset}
\begin{threeparttable}
\begin{tabular*}{0.9\linewidth}{@{\extracolsep{\fill}}lccccc@{}}
\toprule
\textbf{Dataset} & \textbf{Type} & \textbf{Platform} & \textbf{Scale}\tnote{1} & \textbf{Resolution} & \textbf{Categories} \\
\midrule
WebUAV-3M~\cite{zhang2022webuav} & Video & UAV & 3.3M frames & 608$\times$342 & 223 \\
UG\textasciicircum{}2~\cite{vidalmata2020bridging} & Video & UAV & 1{,}217{,}496 frames & --\tnote{2} & 37 \\
Anti-UAV~\cite{jiang2021anti} & Video & UAV & 723{,}000 frames & 640$\times$512 & 1 \\
MOD20~\cite{perera2020multiviewpoint} & Video & UAV & 503{,}086 frames & 720$\times$720 & 20 \\
MDOT~\cite{zhu2020multi} & Video & UAV & 259{,}793 frames & -- & 9 \\
NT-VOT211~\cite{liu2024nt} & Video & UAV & 211{,}000 frames & 1104$\times$818 & 8 \\
UAV123~\cite{mueller2016benchmark} & Video & UAV & 112{,}578 frames & 1280$\times$720 & -- \\
DarkTrack~\cite{ye2022tracker} & Video & UAV & 100{,}377 frames & 1920$\times$1080 & -- \\
UAVDT~\cite{du2018unmanned} & Video & UAV & 80{,}000 frames & 1080$\times$540 & 3 \\
SeaDronesSee~\cite{varga2022seadronessee} & Video & UAV & 54{,}000 frames & 3840$\times$2160 & 1 \\
MDMT~\cite{liu2023robust} & Video & UAV & 39{,}678 frames & 1920$\times$1080 & 3 \\
DroneCrowd~\cite{wen2021detection} & Video & UAV & 33{,}600 frames & 1920$\times$1080 & 1 \\
AU-AIR~\cite{bozcan2020air} & Video & UAV & 32{,}823 frames & 1920$\times$1080 & 8 \\
Small Aircraft Target Detection~\cite{hui2020dataset} & Video & UAV & 16{,}177 frames & 1920$\times$1080 & 1 \\
MOR-UAV~\cite{mandal2020mor} & Video & UAV & 10{,}948 frames & 1280$\times$720--1920$\times$1080 & 2 \\
CrowdFlow~\cite{schroder2018optical} & Video & UAV & 3{,}200 frames & 1280$\times$720 & -- \\
DTB70~\cite{li2017visual} & Video & UAV & 70 sequences & 1280$\times$720 & 3 \\
Okutama-Action~\cite{barekatain2017okutama} & Video & UAV & 43 sequences & 3840$\times$2160 & 12 \\
UCLA Aerial Event Dataset~\cite{shu2015joint} & Video & UAV & 27 sequences & 2386$\times$1723 & 12 \\
UAV-UDC~\cite{zheng2023image} & Video & UAV & 8 sequences & -- & -- \\
Dense Forest Trail~\cite{chen2018learning} & Video & UAV & -- & 1920$\times$1080 & -- \\
OOTB~\cite{chen2024satellite} & Video & Satellite & 29{,}890 frames & -- & 4 \\
SatSOT~\cite{zhao2022satsot} & Video & Satellite & 27{,}664 frames & 12000$\times$5000 & 4 \\
Self-built Data & Video & Satellite & 397 sequences & 1920$\times$1080 & 2 \\
SAT-MTB~\cite{li2023multitask} & Video & Satellite & 249 sequences & 1920$\times$1080 & 14 \\
SV248-SOT~\cite{li2022deep} & Video & Satellite & 248 sequences & -- & 4 \\
AIR-MOT~\cite{he2022multi} & Video & Satellite & 149 sequences & 1920$\times$1080 & 2 \\
EarthNet2021~\cite{requena2021earthnet2021} & Temporal images & Satellite & 2{,}269 sequences & 128$\times$128 & -- \\
\bottomrule
\end{tabular*}
\begin{tablenotes}[flushleft]
\footnotesize
\item[1] ``Frames'' denotes the total number of frames where reported by the original dataset; ``Sequences'' denotes the number of video clips when frame-level counts are not available.
\item[2] ``--'' indicates that the corresponding statistic is not reported by the original dataset.
\end{tablenotes}
\end{threeparttable}
\end{table*}

\subsection{Dataset Description and Analysis}
After preprocessing, the spatiotemporal subset yields 58{,}014 video segments containing approximately 8.8 million frames in total. For datasets that report only sequence-level counts in Table~\ref{tab:dataset}, frame counts are derived from their frame rates and durations during the preprocessing pipeline described above; for sources that do not ship machine-readable frame-rate metadata (AIR-MOT, MDMT, MDOT, NT-VOT211, and OOTB), an explicit 30\,fps processing assumption is used, and 25\,fps is used for DroneCrowd as documented. Every frame-rate value is recorded in the per-clip manifest so that the assumption is traceable. The static subset incorporates widely used RS image datasets, including AID~\cite{xia2017aid}, DIOR~\cite{li2020object}, GID~\cite{tong2020land}, iSAID~\cite{waqas2019isaid}, LoveDA~\cite{wang2021loveda}, and our in-house collections, adding 8 million static images. The static subset is used for the first pre-training stage of the WR-Model, and the spatiotemporal subset is used for the second stage. The full pre-training procedure is detailed in Section~\ref{sec:pretraining}.

The corpus exhibits diversity along three dimensions. The first is source. The corpus draws on multiple satellite systems and a wide range of UAV platforms, each with distinct imaging principles, sensor characteristics, and spectral ranges, and the unified preprocessing pipeline standardizes format and resolution without erasing these sensor-specific characteristics. The two types of platforms also offer complementary observation scales: satellites capture regional and global phenomena, while UAVs contribute high-resolution local observations. The second is resolution. The spatiotemporal subset spans nearly an order of magnitude in spatial resolution, from 640$\times$512 to 3840$\times$2160. The third is temporal scale. UAV videos capture second-scale dynamics such as vehicle and pedestrian motion, satellite videos cover minute- to hour-scale events, and multi-temporal sequences such as EarthNet2021 capture year- to decade-scale environmental evolution. This combination supports the downstream tasks evaluated in Section~\ref{sec:experiments}.
\section{Experiments}
\label{sec:experiments}
We evaluate RingMo-World on eight RS tasks across the four task families: perception, understanding, prediction, and generation. This section first describes the implementation details, then reports results on each task family in turn, and concludes with an ablation study of the WG-Model.

\subsection{Implementation Details}
\label{sec:implementation}

\textbf{WR-Model pre-training.}\quad
The WR-Model adopts a ViT-Large backbone for the encoder, with the temporal self-attention modules added on top, comprising 24 layers and a hidden dimension of 1024. The predictor is a lightweight transformer with 6 layers and a dimension of 384.

The first-stage pre-training runs for 66 epochs with the AdamW optimizer at a learning rate of $5\times 10^{-4}$, using a linear warm-up over the first 3 epochs. The minimum and maximum masking ratios are set to 0.7 and 0.95, respectively. The batch size is 2240, achieved through gradient accumulation. The second stage runs for 16 epochs under the same optimizer and learning-rate configuration, with the same masking-ratio range. All training is conducted on 8 NVIDIA A100 GPUs. The first stage completes in 11 hours 31 minutes of wall time on those 8 GPUs, corresponding to 92 GPU-hours for the stage.

\textbf{WG-Model training.}\quad
We adopt the I2V variant of CogVideoX as the generative backbone for all WG-Model tasks. We curate dedicated training data for each of the three experts introduced in Section~\ref{sec:wg_design}. The SOSB expert is trained on annual change sequences from 1984 to 2020 covering major Chinese cities on Google Earth, supplemented with the SpaceNet dataset and Google's official temporal RS imagery; all sequences are from satellite nadir views. The DOSB expert is trained on observational data from the Changguang satellite constellation, which includes both satellite nadir views and UAV oblique views. The DODB expert is trained on UAV video sequences in which the camera platform and the recorded targets are both in motion, so that object and background displacement are simultaneously present. On the UAV platform, samples are dispatched by a motion index threshold of $\tau=0.7$. The index is computed both inside the target region and outside it, and both values are compared with the same threshold: a target index below the threshold indicates a static target, and a background index below the threshold indicates a static background, so that the two comparisons together select the SOSB, DOSB or DODB expert. Satellite sequences are treated separately, because the displacement that the index measures on that platform stays below the resolving power of the sensor. Across the 118 Changguang sequences the median motion index is 0.09, which corresponds to a mean image-plane displacement of about 0.9 pixels between consecutive frames at the native frame rate, and only a single sequence reaches $\tau=0.7$; reaching the threshold from a road vehicle would require a ground speed of several hundred kilometers per hour. They are therefore assigned by source class: annual change series that differ only in appearance go to SOSB, and staring series that contain a moving object against a static background go to DOSB. DOSB is consequently the only expert that draws on both platforms. The motion index is computed from image-plane displacement between consecutive frames, so it responds to relative camera--scene motion rather than to appearance change; fixed-viewpoint sequences that change only in appearance, such as urban expansion in a satellite nadir time series, consequently yield indices below the threshold. Motion direction is encoded into the text prompt of each training sample.

We set the LoRA rank to 256 and fine-tune each expert for 3{,}000 steps with a learning rate of $1\times 10^{-3}$, except the DODB expert, which is fine-tuned for 5{,}000 steps as detailed in Section~\ref{sec:vp_impl}. The model generates video sequences of 49 frames per inference. This is the inference length. Training clips keep the native length of their source sequence (35 to 38 frames for the annual urban-expansion series, one frame per year over the observed period), and the sampler draws the configured number of frames from each clip at each stage. All training is conducted on 8 NVIDIA A100 GPUs.

\textbf{Metric scope.}\quad
All generative comparisons use Fr\'echet Inception Distance (FID), Fr\'echet Video Distance (FVD), and Inception Score (IS), which compare generated and reference sets as distributions. All compared methods receive the same input frames, prediction horizon and spatial resolution. Paired forecasting accuracy lies outside the scope of this evaluation.

\textbf{Region of interest at inference.}\quad In every downstream evaluation reported in this article, the region of interest is part of the task input. It is used to compute the motion index that selects the expert, so routing operates on the supplied region alone.

\textbf{Training cost.}\quad The three training stages are accounted for separately. Stage~1 runs for 66 epochs on eight A100 GPUs and took 11~h~31~min of wall time, i.e., 92 GPU-hours. Stage~2 runs for 16 epochs and is estimated at approximately 1{,}101 GPU-hours by applying the v2 run's observed rate of about 8.6~h per epoch on eight GPUs to its 16-epoch schedule. WG-Model expert adaptation covers 11{,}000 steps in total, namely 3{,}000 for the SOSB expert, 3{,}000 for the DOSB expert and 5{,}000 for the DODB expert; it is estimated at approximately 270 GPU-hours from 11{,}000 steps at roughly 11~s per step, a rate taken from adaptation runs of the same recipe, corresponding to about 34~h of wall time on the eight-GPU setting. The three stages therefore amount to approximately 1{,}460 GPU-hours. Stage~1 is measured end to end; the other two figures extrapolate measured rates to the published schedules.


\subsection{Perception Tasks}

\subsubsection{RS Video Classification}
\hfill\\
RS video classification assigns a category label to each video clip and supports applications such as monitoring environmental and human activities. We evaluate RingMo-World on this task by attaching a lightweight classification head to the WR-Model encoder.

\textbf{Dataset.}\quad
We use the event recognition in aerial videos (ERA) dataset~\cite{mou2020era}, which contains 2{,}864 human-annotated UAV video clips covering 25 dynamic event categories. Each clip lasts 5 seconds at 24 fps with a spatial resolution of 640$\times$640. We follow the official train/test split.

\textbf{Setup.}\quad
We apply standard video augmentations, including random horizontal and vertical flipping, random rotation within 0$^{\circ}$ to 20$^{\circ}$, random cropping with 16-pixel padding, and illumination jittering. The model is trained for 60 epochs with the AdamW optimizer, a batch size of 16, and a cosine learning rate schedule decaying from $1\times 10^{-3}$ to $1\times 10^{-6}$. Each experiment is repeated 5 times with reshuffled data. We report overall accuracy (OA) as the primary metric.

\textbf{Comparison.}\quad
Table~\ref{tab:era_results} compares RingMo-World with ten video classification baselines. RingMo-World achieves the highest OA among these methods (67.5\%), exceeding TimeSformer by 6.2 percentage points. The models differ in architecture, pre-training objective and training data, so this comparison measures their combined effect over the ten task-specialized baselines published between 2015 and 2022; a recent large-scale self-supervised video baseline lies outside this set.

\begin{table}[htbp]
  \centering
  \renewcommand{\arraystretch}{1.15}
  \caption{Comparison of RS video classification methods on the ERA dataset.}
\label{tab:era_results}
  \resizebox{\linewidth}{!}{%
    \begin{tabular}{lccc}
    \toprule
    \textbf{Method} & \textbf{Backbone} & \textbf{Pre-train} & \textbf{OA (\%)} $\uparrow$ \\
    \midrule
    ResNet~\cite{he2016deep} & ResNet-152 & IN & 56.1 \\
    DenseNet~\cite{huang2017densely} & DenseNet-201 & IN & 62.3 \\
    Multigrid~\cite{wu2020multigrid} & SlowFast & IN & 65.3 \\
    FuTH-Net~\cite{jin2022futh} & Inception-v1 & IN & \underline{66.8} \\
    SlowFast~\cite{feichtenhofer2019slowfast} & SlowFast-ResNet & $-$ & 64.9 \\
    C3D~\cite{tran2015learning} & 3D ConvNet & UCF101 & 31.1 \\
    P3D~\cite{qiu2017learning} & P3D-ResNet-199 & K600 & 53.3 \\
    TRN~\cite{zhou2018temporal} & Inception-v3 & MiT & 64.3 \\
    I3D~\cite{2017Quo} & I3D-Inception-v1 & IN+K400 & 58.5 \\
    TimeSformer~\cite{bertasius2021spacetimeattentionneedvideo} & ViT-L & IN+K400 & 61.3 \\
    \midrule
    \textbf{RingMo-World} & ViT-L & Ours & \textbf{67.5} \\
    \bottomrule
    \end{tabular}%
  }
  
  \vspace{2pt}
  \parbox{\linewidth}{$^1$ ``$-$'' denotes training from scratch without pre-training; IN, K400, K600, and MiT stand for ImageNet, Kinetics-400, Kinetics-600, and Moments in Time, respectively.}
  
  \vspace{2pt}
  \parbox{\linewidth}{$^2$ The best result is in \textbf{bold} and the second-best is \underline{underlined}.}
\end{table}

\textbf{Ablation study.}\quad
Table~\ref{tab3} reports a sequential ablation of spatiotemporally decoupled self-attention (STDA), the hypergraph correlation module (HCM), and progressive multi-modal masking (PMM). OA increases from 65.4\% to 65.8\%, 66.5\%, and 67.5\% as STDA, HCM, and PMM are added in sequence, so each increment is measured on top of the components already included. PMM enters as a single design that combines the progressive masking schedule with its masking types.

\begin{table}[htbp]
\centering
\renewcommand{\arraystretch}{1.25}
\caption{Ablation study of WR-Model components on the RS video classification task.}
\label{tab3}
\begin{threeparttable}
\begin{tabular*}{0.95\linewidth}{@{\extracolsep{\fill}}ccccc@{}}
\toprule
\textbf{STDA} & \textbf{HCM} & \textbf{PMM} & \textbf{Pre-train} & \textbf{ERA (\%)} $\uparrow$ \\
\midrule
\ding{55}   & \ding{55}   & \ding{55}   & \multirow{4}{*}{Ours} & 65.4 \\
\ding{51}   & \ding{55}   & \ding{55}   &                       & 65.8 \\
\ding{51}   & \ding{51}   & \ding{55}   &                       & \underline{66.5} \\
\ding{51}   & \ding{51}   & \ding{51}   &                       & \textbf{67.5} \\
\bottomrule
\end{tabular*}
\begin{tablenotes}[flushleft]
\footnotesize
\item The best result is in \textbf{bold} and the second-best is \underline{underlined}.
\end{tablenotes}
\end{threeparttable}
\end{table}

\subsubsection{RS Time-Series Image Segmentation}
\hfill\\
Time-series image segmentation produces a segmentation map for the most recent frame given a sequence of historical observations. It supports urban planning, ecological monitoring, and land-use analysis. We use this task to evaluate the WR-Model representations on dense pixel-level prediction.

\textbf{Dataset.}\quad
We evaluate the pre-trained WR-Model on DynamicEarthNet~\cite{toker2022dynamicearthnet} for satellite imagery and UAVid~\cite{lyu2020uavid} for UAV imagery. DynamicEarthNet contains 75 satellite image sequences, each consisting of 730 daily observations at 1024$\times$1024 resolution. The official split has 55 training, 10 validation, and 10 test sequences. Pixel-wise monthly annotations are provided for 7 land-use and land-cover classes: impervious surfaces, agriculture, forest and other vegetation, wetlands, soil, water, and snow and ice. UAVid is a high-resolution oblique-view town-scene video dataset at resolutions of 4096$\times$2160 and 3840$\times$2160. Following the UAVid 2020 version, we use the official 20 training and 7 validation sequences. The dataset contains 8 semantic classes covering buildings, roads, vegetation, vehicles, pedestrians, and background clutter. For both datasets, input frames are cropped into 512$\times$512 patches before being fed into the model.

\textbf{Setup.}\quad
We build the segmentation framework on MMSegmentation. Following CFFM~\cite{sun2022vssCFFM}, we replace its MiT-based extractor with the pre-trained WR-Model encoder, while retaining the CFFM temporal correlation module and segmentation head. This setup isolates the effect of the upstream representation. Following CFFM's input protocol, we feed 4 historical frames sampled at an interval of 1 into the model. Standard CFFM data augmentations are retained. The model is optimized with AdamW at a learning rate of 6$\times$ 10$^{-5}$, an effective batch size of 8, and a polynomial learning-rate decay with power 1. The encoder is initialized from the WR-Model pre-trained weights. At test time, the input is fed at its original size without test-time augmentation.

We report mean Intersection over Union (mIoU) as the primary metric:
\begin{equation}
  \mathrm{mIoU} = \frac{1}{k+1} \sum_{i=0}^{k} \frac{p_{ii}}{\sum_{j=0}^{k} p_{ij} + \sum_{j=0}^{k} p_{ji} - p_{ii}},
\end{equation}
where $k+1$ is the number of classes and $p_{ij}$ is the number of pixels of class $i$ predicted as class $j$. We also report overall accuracy (OA), defined as the proportion of correctly classified pixels over all pixels.

\textbf{Comparison.}\quad
Table~\ref{tab:tss_results} reports segmentation results on DynamicEarthNet and UAVid. RingMo-World outperforms all baselines on both datasets. The most direct comparison is with the V-JEPA baseline, which uses the same ViT-L backbone but is pre-trained on natural-scene videos. RingMo-World improves the DynamicEarthNet mIoU by 1.9 points over V-JEPA, showing that RS-specific pre-training transfers more effectively to dense prediction than generic visual pre-training.

\begin{table}[htbp]
  \centering
  \renewcommand{\arraystretch}{1.35}
  \setlength{\tabcolsep}{4pt}
  \caption{Comparison of RS time-series image segmentation methods on DynamicEarthNet (DyN) and UAVid.}
  \label{tab:tss_results}
  \begin{threeparttable}
  \begin{tabular*}{\linewidth}{@{\extracolsep{\fill}}lcccc@{}}
  \toprule
  \multirow{2}{*}{\textbf{Method}} &
  \multirow{2}{*}{\textbf{Backbone}} &
  \multirow{2}{*}{\textbf{Pre-train}} &
  \multicolumn{2}{c}{\textbf{Dataset (mIoU / OA)}} \\
  \cmidrule(lr){4-5}
  & & & \textbf{DyN} $\uparrow$ & \textbf{UAVid} $\uparrow$ \\
  \midrule
  UNetformer~\cite{wang2022unetformer} & ResNet & IM1k-SP\tnote{1} & 41.41 / 69.31 & 71.66 / 88.64 \\
  CFFM~\cite{sun2022vssCFFM}           & MiT-b5 & IM1k-SP\tnote{1} & \underline{42.35 / 69.93} & 72.36 / \underline{89.11} \\
  V-JEPA~\cite{assran2023self}         & ViT-L  & V-JEPA           & 41.26 / 69.51 & \underline{72.91} / 89.01 \\
  \midrule
  \textbf{RingMo-World}                & ViT-L  & Ours             & \textbf{43.16 / 71.28} & \textbf{73.23 / 90.05} \\
  \bottomrule
  \end{tabular*}
  \begin{tablenotes}[flushleft]
  \footnotesize
  \item[1] IM1k-SP denotes supervised pre-training on ImageNet-1k.
  \item[2] The best result is in \textbf{bold} and the second-best is \underline{underlined}.
  \end{tablenotes}
  \end{threeparttable}
\end{table}

\begin{figure}
    \centering
    \includegraphics[width=1.0\linewidth]{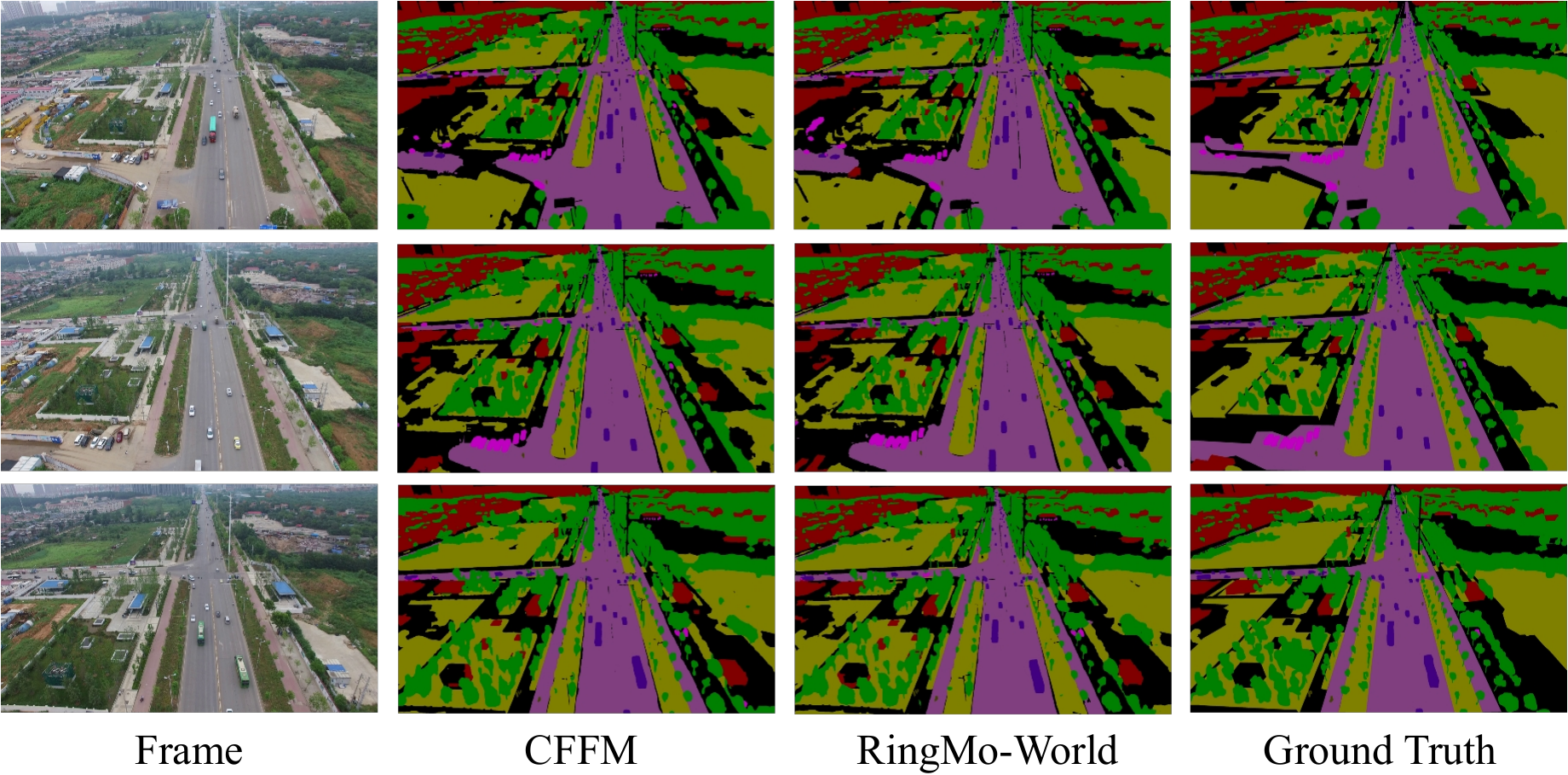}
    \caption{Qualitative comparison of RS time-series image segmentation on a UAVid sequence.}
    \label{fig:tss-visualization}
\end{figure}

\textbf{Visualization.}\quad
Figure~\ref{fig:tss-visualization} shows qualitative results on a UAVid sequence. Our predictions are closer to the ground truth, consistent with the higher mIoU reported in Table~\ref{tab:tss_results}.

\subsection{Understanding Tasks}

\subsubsection{RS Video Understanding}
\hfill\\
RS video understanding extracts high-level semantic information from RS videos and remains underexplored, largely due to the lack of paired video-language data. We focus on video description, the task of generating natural-language captions for video content, and use it to evaluate the WR-Model in a multimodal setting. Following the VILA1.5 framework~\cite{Lin2023VILAOP}, we replace its CLIP visual encoder with the WR-Model and align visual features with a frozen large language model (LLM) through a cross-attention projector.

\textbf{Dataset.}\quad
\label{caption}
We curate a video description dataset from the video sources listed in Table~\ref{tab:dataset}, since no public RS video description dataset is available. It includes UAV-captured videos and short-horizon satellite videos, supplemented with long-horizon satellite videos collected from public sources, all processed through the same preprocessing pipeline. The final dataset contains 3{,}083 video segments spanning urban, rural, and oceanic scenes, with 2{,}772 used for training and 311 for evaluation.

\textbf{Setup.}\quad
Each video is uniformly sampled into 8 keyframes, and frames are standardized to 384$\times$384. We adopt the direct preference optimization (DPO)~\cite{Rafailov2023DirectPO} training strategy. The chosen captions are the ones generated by the procedure described above, and the rejected captions are null. Only the cross-attention projector is trainable; the visual encoder and the LLM remain frozen. The learning rate is 1$\times$ 10$^{-3}$. We report BLEU~\cite{papineni-etal-2002-bleu} and CIDEr~\cite{Vedantam2014CIDErCI} as evaluation metrics. All experiments are conducted on a single NVIDIA A40 GPU.

\begin{table}[htbp]
\centering
\small
\renewcommand{\arraystretch}{1.3}
\caption{Comparison of RS video description methods.}
\label{tab:vu_results}
\begin{threeparttable}
\begin{tabular*}{\linewidth}{@{\extracolsep{\fill}}lccc@{}}
\toprule
\textbf{Method} & \textbf{BLEU} $\uparrow$ & \textbf{CIDEr} $\uparrow$ & \textbf{LLM size} \\
\midrule
VILA1.5~\cite{Lin2023VILAOP}             & 0.0182             & 0.0100             & 3B  \\
VILA1.5~\cite{Lin2023VILAOP}             & \underline{0.0199} & \underline{0.0154} & 13B \\
Video-LLaMA~\cite{Zhang2023VideoLLaMAAI} & 0.0124             & 0.0148             & 7B  \\
InternVL2.0~\cite{chen2024internvl}      & 0.0166             & 0.0118             & 8B  \\
\midrule
RingMo-World                             & 0.0161             & 0.0114             & 3B  \\
\textbf{RingMo-World}                    & \textbf{0.0221}    & \textbf{0.0170}    & 8B  \\
\bottomrule
\end{tabular*}
\begin{tablenotes}[flushleft]
\footnotesize
\item[] The best result is in \textbf{bold} and the second-best is \underline{underlined}.
\end{tablenotes}
\end{threeparttable}
\end{table}

\textbf{Comparison.}\quad
Table~\ref{tab:vu_results} reports the comparison with existing video-language models. With only the projector trained and the LLM kept frozen, RingMo-World with an 8B-parameter LLM achieves the highest BLEU and CIDEr, and surpasses VILA1.5 with a 13B LLM. The most direct comparison is with VILA1.5 at the 3B scale, since the two share the same projector-and-LLM architecture and differ only in the visual encoder. RingMo-World at 3B is competitive with VILA1.5-3B, and the advantage becomes pronounced at 8B. The spatiotemporal understanding learned by the WR-Model, when paired with a cross-attention projector, provides a stronger inductive bias for RS video description than scaling up a general-purpose visual encoder.

\begin{figure}[!t]
    \centering
    \includegraphics[width=\linewidth]{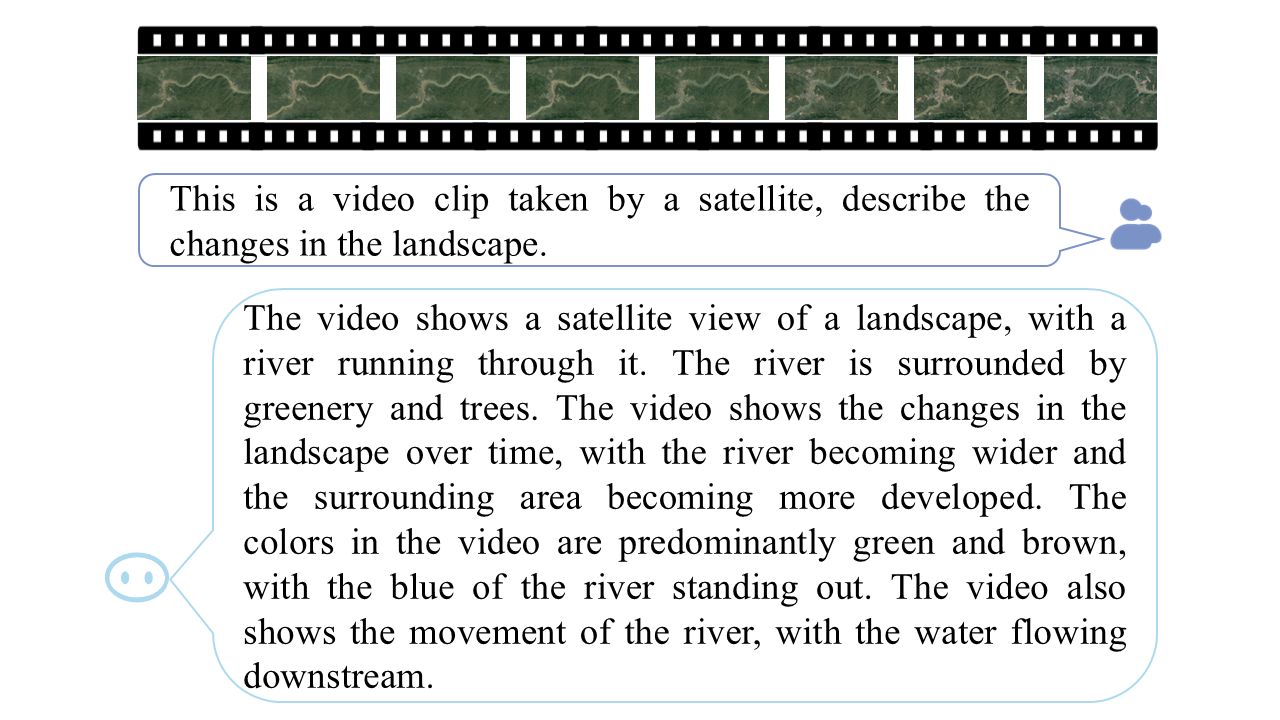}
    \caption{An example of RS video description generated by RingMo-World on a satellite video clip.}
    \label{fig:vu-visualization}
\end{figure}

\textbf{Visualization.}\quad
Fig.~\ref{fig:vu-visualization} shows an example of a satellite video description produced by RingMo-World. Given the prompt asking for landscape changes, the model produces a coherent caption that captures both the static scene composition and the temporal evolution of the river, including its widening over time and the development of surrounding areas.

\subsubsection{RS Scene Graph Generation}
\hfill\\
Scene graph generation (SGG) extracts entities and their pairwise relationships from images and serves as a high-level visual reasoning task. RS imagery introduces additional challenges, including a high-altitude viewpoint and far more varied inter-object relationships across scales. We use this task to evaluate the spatial reasoning capability of the WR-Model.

\textbf{Dataset.}\quad
We use Recon1M~\cite{recon1m}, a large-scale RS-SGG benchmark containing over one million object instances across more than 40{,}000 images, with spatial resolutions ranging from 0.3\,m to 0.8\,m, sourced from high-resolution satellites and Google Earth. The dataset annotates 60 object categories with oriented bounding boxes and defines 9 relation categories tailored to RS scenarios. The split allocates half of the images to training, one-sixth to validation, and one-third to testing.

\textbf{Setup.}\quad
We fine-tune the model using Adam with momentum 0.9 and weight decay 0. The learning rate follows a cosine schedule that gradually decays from 1$\times$ 10$^{-3}$ to 1$\times$ 10$^{-6}$. The batch size is 10. Evaluation follows the MMRelation protocol. All experiments are conducted on 6 NVIDIA GeForce RTX 4090 GPUs.

\textbf{Comparison.}\quad
To evaluate the WR-Model on RS-SGG, we adapt SQUAT~\cite{squat}, a quad-attention-based scene graph generation method that performs context-aware reasoning over jointly updated node and edge features. We replace its first-stage Faster R-CNN backbone with the pre-trained WR-Model and refer to the resulting variant as ViT-SQUAT. SQUAT's relation classifier is retained for the second-stage reasoning. As shown in Table~\ref{tab:sgg_results}, RingMo-World consistently outperforms the representative baselines IMP~\cite{imp}, MOTIFS~\cite{motifs}, and PENet~\cite{pe} at R@20, R@50, and R@100. The gain is most pronounced at R@20, the threshold most sensitive to feature discriminability, where the WR-Model encoder consistently helps the model rank fine-grained object relationships more accurately under tight recall budgets.

\begin{figure*}[t]
\centering
\begingroup
\captionsetup[subfloat]{
    font={scriptsize,rm},
    labelfont={scriptsize,rm},
    justification=centering
}
\subfloat[Ground Truth]{%
    \includegraphics[width=.19\linewidth]{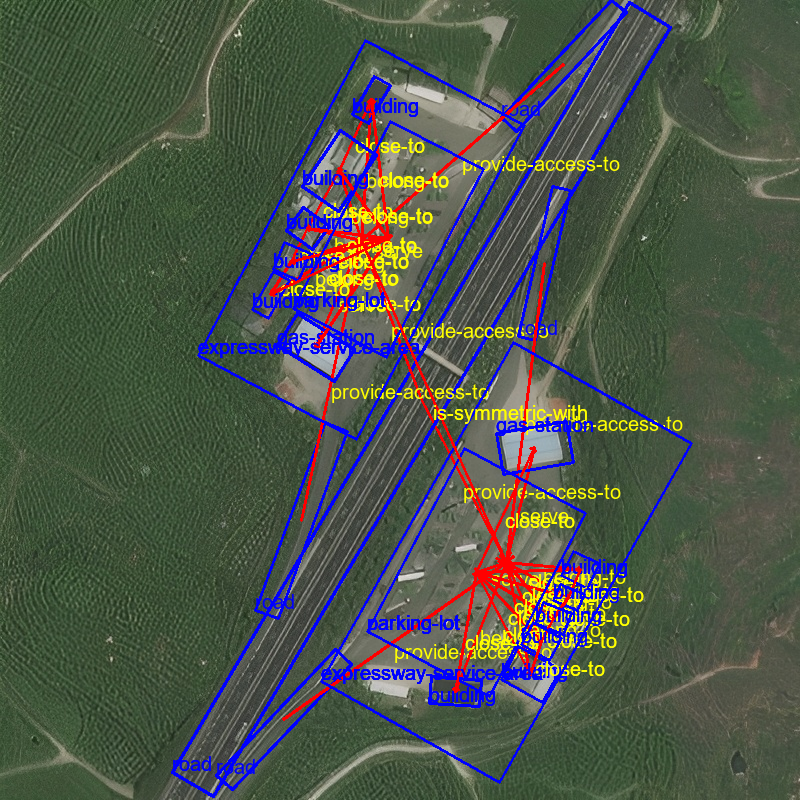}%
    \label{fig:gt}%
}\hfill
\subfloat[IMP]{%
    \includegraphics[width=.19\linewidth]{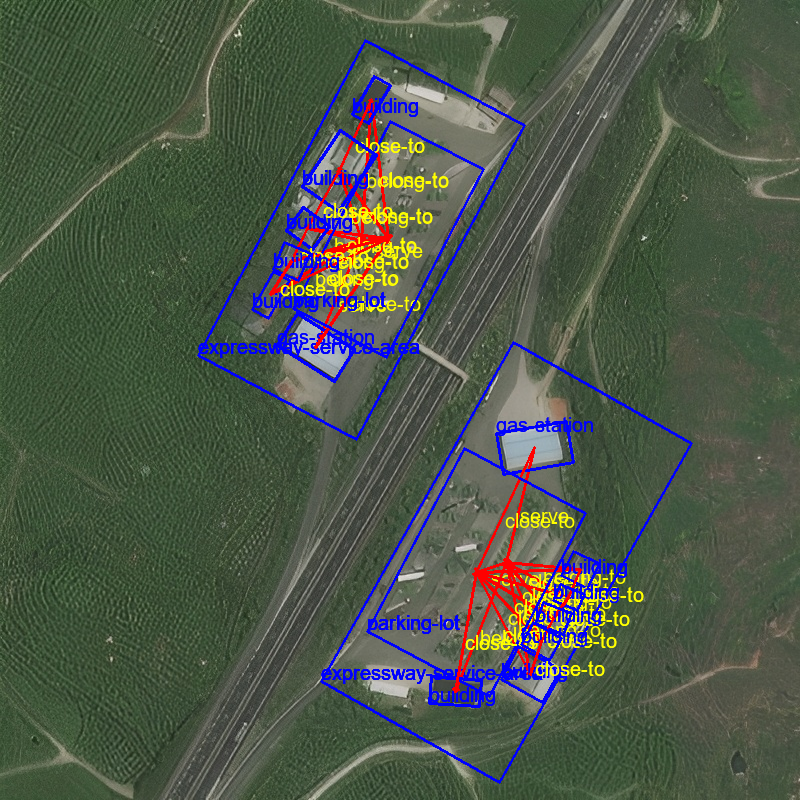}%
    \label{fig:imp}%
}\hfill
\subfloat[MOTIFS]{%
    \includegraphics[width=.19\linewidth]{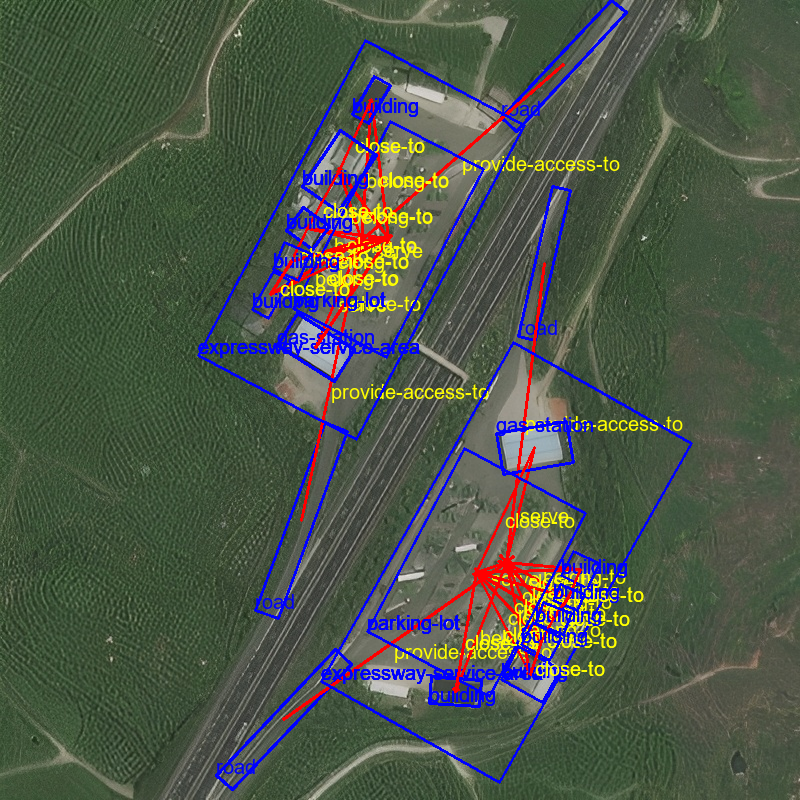}%
    \label{fig:motifs}%
}\hfill
\subfloat[PENet]{%
    \includegraphics[width=.19\linewidth]{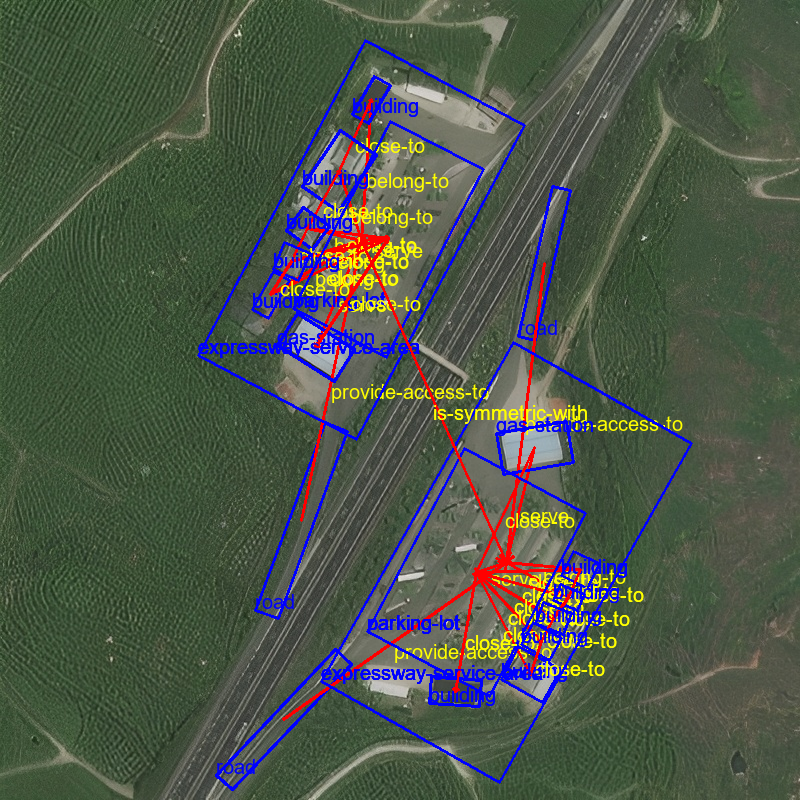}%
    \label{fig:pe}%
}\hfill
\subfloat[RingMo-World]{%
    \includegraphics[width=.19\linewidth]{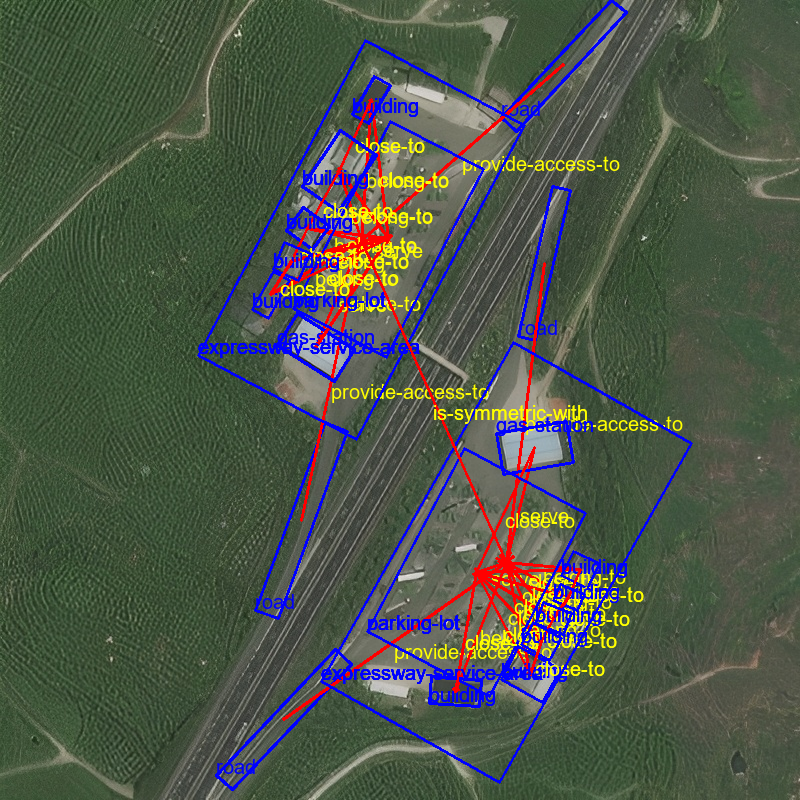}%
    \label{fig:vitsquat}%
}
\endgroup
\caption{Qualitative comparison on the RS scene graph generation task.}
\label{fig:sgg}
\end{figure*}

\begin{table}[htbp]
\centering
\small
\renewcommand{\arraystretch}{1.3}
\caption{Comparison of RS scene graph generation methods on Recon1M.}
\label{tab:sgg_results}
\begin{threeparttable}
\setlength{\tabcolsep}{4pt}
\begin{tabular}{lcccc}
\toprule
\textbf{Method} & \textbf{R@20} $\uparrow$ & \textbf{R@50} $\uparrow$ & \textbf{R@100} $\uparrow$ & \textbf{R@500} $\uparrow$ \\
\midrule
IMP~\cite{imp}        & 57.8              & 72.0              & 80.2              & 90.4 \\
MOTIFS~\cite{motifs}  & \underline{61.3}  & \underline{77.1}  & \underline{86.2}  & \textbf{95.1} \\
PENet~\cite{pe}       & 60.8              & 76.2              & 85.2              & 94.1 \\
\midrule
\textbf{RingMo-World} & \textbf{62.3}     & \textbf{77.8}     & \textbf{86.9}     & \underline{94.3} \\
\bottomrule
\end{tabular}
\begin{tablenotes}[flushleft]
\footnotesize
\item[] The best result is in \textbf{bold} and the second-best is \underline{underlined}.
\end{tablenotes}
\end{threeparttable}
\end{table}

\textbf{Visualization.}\quad
Fig.~\ref{fig:sgg} provides qualitative comparisons across methods. RingMo-World captures long-range relationships between objects more reliably than the baselines under identical experimental conditions, particularly in scenes involving spatially distant but semantically related entities.

\subsection{Predictive Tasks}

\subsubsection{RS Video Prediction}
\hfill\\
RS video prediction forecasts future frames from historical observations and supports applications such as meteorology, geology, agriculture, and disaster monitoring. We evaluate the WG-Model on this task. The model takes 4 starting frames as input and predicts the next 4 frames in a single forward pass.

\textbf{Dataset.}\quad
As no public RS-specific video prediction dataset is available, we adapt the ERA dataset~\cite{mou2020era}, which was originally designed for video understanding, into a video prediction benchmark. ERA contains 2{,}864 UAV videos at 24 fps over 5 seconds, at a spatial resolution of 640$\times$640. From each video, we apply non-overlapping sliding windows of length 40 and uniformly sample 8 frames per window. The first 4 frames serve as input and the next 4 as ground truth. All frames are resized to 256$\times$256. The resulting dataset consists of 4{,}415 training, 1{,}250 validation, and 2{,}918 test sequences.

\textbf{Setup.}\quad
\label{sec:vp_impl}
We fine-tune the DODB expert's LoRA layers for 5{,}000 steps at rank 256 with a learning rate of 1 $\times$ 10$^{-4}$. At inference, we use a classifier-free-guided Denoising Diffusion Implicit Model (DDIM) sampler. The prompt for each sample is the caption automatically generated from its first frame. We report FID, FVD, and IS as evaluation metrics. Lower FID and FVD indicate better visual and temporal fidelity, and higher IS indicates greater diversity.

\textbf{Comparison.}\quad
We compare RingMo-World against four widely used video prediction baselines: ConvLSTM~\cite{shi2015convolutional}, MIM~\cite{8953605}, PhyDNet~\cite{DBLP:journals/corr/abs-2003-01460}, and SimVP~\cite{gao2022simvp}. All baselines are implemented following the OpenSTL repository, and the optimizer, learning rate, and batch size match the setup described above. Table~\ref{tab:vp_results} shows that RingMo-World achieves the best performance across all three metrics. Compared with the strongest baseline SimVP, RingMo-World reduces FID by 17.8\% and FVD by 35.6\%, while improving IS.

\begin{table}[htbp]
  \centering
  \small
  \renewcommand{\arraystretch}{1.35}
  \caption{Comparison of RS video prediction methods on the ERA-derived benchmark.}
  \label{tab:vp_results}
  \begin{threeparttable}
  \begin{tabular*}{\linewidth}{@{\extracolsep{\fill}}lccc@{}}
    \toprule
    \textbf{Method} & \textbf{FID} $\downarrow$ & \textbf{FVD} $\downarrow$ & \textbf{IS} $\uparrow$ \\
    \midrule
    ConvLSTM~\cite{shi2015convolutional}             & 278.56            & 6.65             & 3.01 $\pm$ 0.39 \\
    PhyDNet~\cite{DBLP:journals/corr/abs-2003-01460} & 115.67            & 4.89             & 4.36 $\pm$ 0.43 \\
    MIM~\cite{8953605}                               & 78.41             & 2.65             & 5.36 $\pm$ 0.38 \\
    SimVP~\cite{gao2022simvp}                        & \underline{65.75} & \underline{2.05} & \underline{5.87 $\pm$ 0.47} \\
    \midrule
    \textbf{RingMo-World}                            & \textbf{54.02}    & \textbf{1.32}    & \textbf{6.37 $\pm$ 0.45} \\
    \bottomrule
    \end{tabular*}
    \begin{tablenotes}[flushleft]
    \footnotesize
    \item[] The best result is in \textbf{bold} and the second-best is \underline{underlined}.
    \end{tablenotes}
    \end{threeparttable}
\end{table}

\subsubsection{Urban Expansion Prediction}
\hfill\\
Urban expansion prediction forecasts how cities evolve over multi-year horizons, providing decision support for urban planning, sustainable development, and infrastructure management. We frame it as a frame-prediction task: given the first 4 frames of a city, the model predicts the next 4 frames.

\textbf{Dataset.}\quad
Due to the lack of large-scale urban-expansion datasets in the RS domain, we curate one ourselves. We collect annual satellite imagery from Google Earth covering all major Chinese cities from 1984 to 2020. For each city, we extract a 512$\times$512-pixel sequence of 37 frames centered on the urban core. The training set covers 300 cities across the Northeast, East China, Central China, Northwest, Southwest, and the four direct-administered municipalities, and the validation set covers 75 cities in North China and South China. The dataset contains 13{,}875 frames (375 cities $\times$ 37 frames) spanning a wide range of landscapes, including mountains, plains, deserts, suburbs, and coasts.

\textbf{Setup.}\quad
We fine-tune the SOSB expert with the training settings used in Section~\ref{sec:vp_impl}. At inference, we use a classifier-free DDIM sampler with the uniform prompt: ``\textit{A time-lapse sequence of satellite images capturing the transformation of a landscape, where an undeveloped rural area gradually evolves into a densely populated cityscape.}'' We report FID, FVD, and IS as evaluation metrics.

\textbf{Comparison.}\quad
Table~\ref{tab:pre1} compares RingMo-World with ConvLSTM~\cite{shi2015convolutional}, PhyDNet~\cite{DBLP:journals/corr/abs-2003-01460}, MIM~\cite{8953605}, and SimVP~\cite{gao2022simvp}. RingMo-World achieves the lowest FVD (2.35), a 26.6\% reduction relative to SimVP, but has a higher FID (82.65 versus 64.93). Its IS is comparable to those of SimVP and MIM.

\begin{table}[htbp]
  \centering
  \small
  \renewcommand{\arraystretch}{1.35}
  \caption{Comparison of urban expansion prediction methods on the urban expansion dataset.}
  \label{tab:pre1}
  \begin{threeparttable}
  \begin{tabular*}{\linewidth}{@{\extracolsep{\fill}}lccc@{}}
    \toprule
    \textbf{Method} & \textbf{FID} $\downarrow$ & \textbf{FVD} $\downarrow$ & \textbf{IS} $\uparrow$ \\
    \midrule
    ConvLSTM~\cite{shi2015convolutional}             & 249.80            & 9.61             & 1.68 $\pm$ 0.09 \\
    PhyDNet~\cite{DBLP:journals/corr/abs-2003-01460} & 131.61            & 5.04             & 2.12 $\pm$ 0.24 \\
    MIM~\cite{8953605}                               & \underline{69.82} & 3.28             & \textbf{2.58 $\pm$ 0.42} \\
    SimVP~\cite{gao2022simvp}                        & \textbf{64.93}    & \underline{3.20} & 2.54 $\pm$ 0.36 \\
    \midrule
    \textbf{RingMo-World}                            & 82.65             & \textbf{2.35}    & \underline{2.56 $\pm$ 0.31} \\
    \bottomrule
    \end{tabular*}
    \begin{tablenotes}[flushleft]
    \footnotesize
    \item[] The best result is in \textbf{bold} and the second-best is \underline{underlined}.
    \end{tablenotes}
    \end{threeparttable}
\end{table}

\subsection{Generative Tasks}

\subsubsection{RS Video Frame Interpolation}
\hfill\\
RS video frame interpolation generates intermediate frames between observed frames and enhances the temporal resolution of RS sequences for downstream applications such as continuous environmental monitoring. We evaluate the WG-Model on this task. The model takes 4 starting frames as input and predicts the intermediate frames between them.

\textbf{Dataset.}\quad
We reuse the ERA-derived dataset constructed for RS video prediction and keep its train/validation/test split, ensuring matched conditions across the two tasks.

\textbf{Setup.}\quad
The training configuration matches that used in Section~\ref{sec:vp_impl}. At inference, we use a classifier-free DDIM sampler with a uniform prompt: ``\textit{A drone-captured video, where both the target and background are dynamic, with the goal of predicting the intermediate frames.}'' We report FID, FVD, and IS as evaluation metrics.

\textbf{Comparison.}\quad
We compare RingMo-World against four contemporary frame interpolation methods. AMT~\cite{li2023amt} constructs bidirectional correlation volumes for fine-grained flow estimation. EMA-VFI~\cite{zhang2023extracting} extracts motion and appearance information through a unified operation. GI~\cite{wang2024generative} adapts a pre-trained large-scale image-to-video diffusion model for keyframe interpolation. RIFE~\cite{huang2022real} estimates intermediate flows end-to-end via a lightweight IFNet. Table~\ref{tab:3} shows that RingMo-World achieves the best performance across all three metrics. The largest relative gain is on FVD, which drops by 15.4\% over the strongest baseline RIFE, while IS also improves. The WG-Model produces intermediate frames that are more visually plausible and more temporally coherent than methods specialized for frame interpolation, which we attribute to the rich spatiotemporal priors transferred from WR-Model pre-training. The advantage is most pronounced on FVD, the metric most sensitive to temporal consistency.

\begin{figure*}
\centering
\includegraphics[width=1\linewidth]{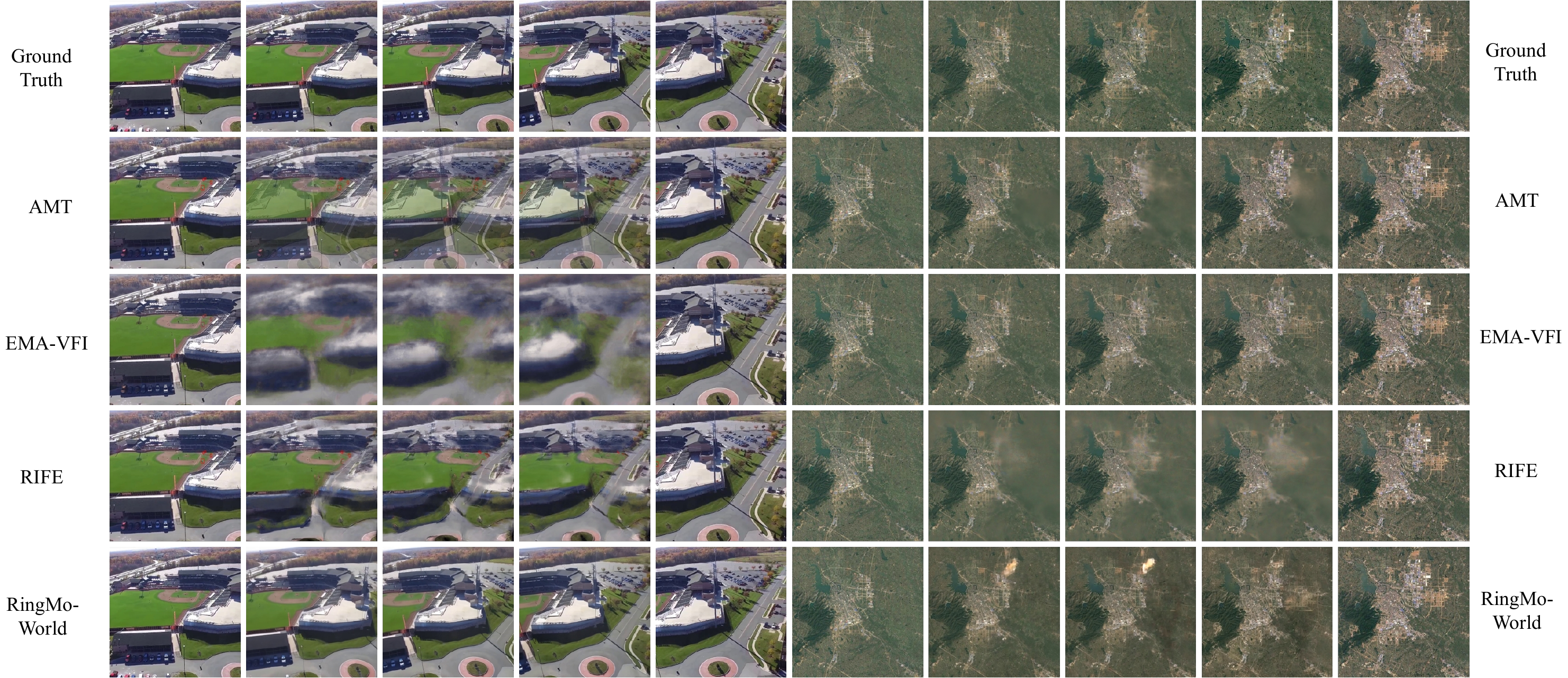}
\caption{Qualitative comparisons on the RS video frame interpolation task (left) and the urban expansion frame interpolation task (right).}
\label{fig:interpolation_combined}
\end{figure*}

\textbf{Visualization.}\quad
The left half of Fig.~\ref{fig:interpolation_combined} shows qualitative comparisons on the RS video frame interpolation task. EMA-VFI introduces blur and cloud-like artifacts in the intermediate frames. RIFE distorts the scene geometry, particularly around the stadium and surrounding paths. The frames generated by RingMo-World remain sharp and geometrically consistent across the interpolated range, in line with the metrics in Table~\ref{tab:3}.

\vspace*{0.3\baselineskip}
\begin{table}[htbp]
    \centering
    \small
    \renewcommand{\arraystretch}{1.35}
    \caption{Comparison of RS video frame interpolation methods on the ERA-derived benchmark.}
    \label{tab:3}
    \begin{threeparttable}
    \begin{tabular*}{\linewidth}{@{\extracolsep{\fill}}lccc@{}}
    \toprule
    \textbf{Method} & \textbf{FID} $\downarrow$ & \textbf{FVD} $\downarrow$ & \textbf{IS} $\uparrow$ \\
    \midrule
    AMT-S~\cite{li2023amt}             & 178.19             & 15.59             & 3.71 $\pm$ 0.55 \\
    EMA-VFI~\cite{zhang2023extracting} & 268.13             & 20.16             & 3.51 $\pm$ 0.62 \\
    GI~\cite{wang2024generative}       & \underline{116.34} & 15.69             & 3.63 $\pm$ 0.62 \\
    RIFE~\cite{huang2022real}          & 117.28             & \underline{11.56} & \underline{3.81 $\pm$ 0.62} \\
    \midrule
    \textbf{RingMo-World}              & \textbf{105.52}    & \textbf{9.78}     & \textbf{4.28 $\pm$ 0.31} \\
    \bottomrule
    \end{tabular*}
    \begin{tablenotes}[flushleft]
    \footnotesize
    \item[] The best result is in \textbf{bold} and the second-best is \underline{underlined}.
    \end{tablenotes}
    \end{threeparttable}
\end{table}

\subsubsection{Urban Expansion Frame Interpolation}
\hfill\\
Urban expansion frame interpolation predicts intermediate frames between widely separated time points in long-horizon urban observation sequences, where typically only initial and final stages of urban development are captured. Accurate interpolation provides a continuous view of land-use evolution and supports analysis of urban growth patterns.

\textbf{Dataset.}\quad
We reuse the urban expansion dataset described in the urban expansion prediction task.

\textbf{Setup.}\quad
The training configuration matches that used in urban expansion prediction. At inference, we use a classifier-free DDIM sampler with the uniform prompt: ``\textit{A time-lapse satellite image sequence showing an undeveloped rural area changing into a densely populated urban area.}'' We report FID and FVD as evaluation metrics.

\textbf{Comparison.}\quad
We use the frame interpolation baselines from the previous task, replacing GI with IFRNet-S~\cite{kong2022ifrnet}. In Table~\ref{tab:4}, RingMo-World achieves the highest mean IS (2.43), while EMA-VFI obtains the lowest FID (149.06) and FVD (2.68). RingMo-World obtains 166.65 and 3.51, respectively.

\textbf{Visualization.}\quad
The right half of Fig.~\ref{fig:interpolation_combined} compares urban expansion interpolation results. AMT, EMA-VFI, and RIFE show color fading and loss of land-cover texture. RingMo-World retains built-up texture in several frames but also produces visible artifacts. In the second and third interpolated frames, an elongated warm-colored patch appears over farmland but is absent from the reference sequence. The fourth frame contains diffuse gray haze that obscures building details.

\begin{table}[tbp]
    \centering
    \small
    \renewcommand{\arraystretch}{1.15}
    \caption{Comparison of urban expansion frame interpolation methods on the urban expansion dataset.}
    \label{tab:4}
    \begin{threeparttable}
    \begin{tabular*}{\linewidth}{@{\extracolsep{\fill}}lccc@{}}
    \toprule
    \textbf{Method} & \textbf{FID} $\downarrow$ & \textbf{FVD} $\downarrow$ & \textbf{IS} $\uparrow$ \\
    \midrule
    AMT-S~\cite{li2023amt}             & \underline{155.93} & \underline{2.84} & \underline{1.97 $\pm$ 0.35} \\
    EMA-VFI~\cite{zhang2023extracting} & \textbf{149.06}    & \textbf{2.68}    & 1.88 $\pm$ 0.36 \\
    IFRNet-S~\cite{kong2022ifrnet}     & 239.87             & 6.05             & 1.88 $\pm$ 0.20 \\
    RIFE~\cite{huang2022real}          & 156.39             & 3.11             & \underline{1.97 $\pm$ 0.31} \\
    \midrule
    \textbf{RingMo-World}              & 166.65             & 3.51             & \textbf{2.43 $\pm$ 0.32} \\
    \bottomrule
    \end{tabular*}
    \begin{tablenotes}[flushleft]
    \footnotesize
    \item[] The best result is in \textbf{bold} and the second-best is \underline{underlined}.
    \end{tablenotes}
    \end{threeparttable}
\end{table}

\textbf{Ablation study.}\quad
Table~\ref{tab:5} evaluates WR-Model feature conditioning and LoRA adaptation within the SOSB expert. Removing either component increases FID and FVD. Adding LoRA to WR-Model features reduces FID from 191.80 to 166.65 and FVD from 5.69 to 3.51, while mean IS decreases from 2.53 to 2.43. This ablation evaluates adaptation within one expert.

\begin{table}[htbp]
\centering
\small
\renewcommand{\arraystretch}{1.4}
\caption{Ablation study of the WG-Model on the urban expansion frame interpolation task.}
\label{tab:5}
\begin{threeparttable}
\setlength{\tabcolsep}{3pt}
\begin{tabular*}{\linewidth}{@{\extracolsep{\fill}}ccccc@{}}
\toprule
\makecell{\textbf{WR-Model}\\\textbf{features}} & \textbf{LoRA Expert} & \textbf{FID} $\downarrow$ & \textbf{FVD} $\downarrow$ & \textbf{IS} $\uparrow$ \\
\midrule
\ding{55}   & \ding{51}  & \underline{171.87} & \underline{4.92} & 2.21 $\pm$ 0.29 \\
\ding{51}   & \ding{55}  & 191.80             & 5.69             & \textbf{2.53 $\pm$ 0.30} \\
\ding{51}   & \ding{51}  & \textbf{166.65}    & \textbf{3.51}    & \underline{2.43 $\pm$ 0.32} \\
\bottomrule
\end{tabular*}
\begin{tablenotes}[flushleft]
\footnotesize
\item[] The best result is in \textbf{bold} and the second-best is \underline{underlined}.
\end{tablenotes}
\end{threeparttable}
\end{table}

\textbf{Expert partition versus a shared adapter.}\quad
Table~\ref{tab:6} asks whether the adapter budget should be split by regime at all.
Both models share the backbone, conditioning branch, data, optimizer and schedule, and the same total
adapter rank of 384.
Because every urban-expansion clip is SOSB, only one branch is trained or executed; the other two
receive no gradient, so the test is whether dedicating part of the budget to one regime beats sharing
all of it, not whether routing helps.
With one third of the capacity, the dedicated branch still lowers FID by 6.24 and FVD by 0.345 on the
75 validation cities; IS is comparable (2.56 versus 2.57).

\begin{table}[htbp]
\centering
\small
\renewcommand{\arraystretch}{1.4}
\caption{Partitioned experts versus a single shared adapter on the urban expansion frame interpolation task.}
\label{tab:6}
\begin{threeparttable}
\setlength{\tabcolsep}{4pt}
\begin{tabular*}{\linewidth}{@{\extracolsep{\fill}}lccc@{}}
\toprule
\textbf{Adapter configuration} & \textbf{FID} $\downarrow$ & \textbf{FVD} $\downarrow$ & \textbf{IS} $\uparrow$ \\
\midrule
Single shared adapter & 175.46 & 3.13 & \textbf{2.57 $\pm$ 0.28} \\
Regime-partitioned (SOSB active) & \textbf{169.22} & \textbf{2.79} & 2.56 $\pm$ 0.34 \\
\bottomrule
\end{tabular*}
\begin{tablenotes}[flushleft]
\footnotesize
\item[] FID is computed per city on the terminal frames of the prediction windows and averaged over the 75 validation cities; FVD is computed on one four-frame sequence per city. IS uses the same generated frames.
\end{tablenotes}
\end{threeparttable}
\end{table}

\section{Conclusion}
We presented RingMo-World, a world modeling framework for RS that jointly supports perception, understanding, prediction, and generation. The framework has two components. The WR-Model learns spatiotemporal representations through a JEPA-based predictive objective, with a spatiotemporally decoupled self-attention design, a hypergraph correlation module, and a two-stage pre-training schedule that exploits the asymmetric availability of static and spatiotemporal RS data. The WG-Model adapts a frozen video generation backbone to RS by injecting WR-Model features as conditioning signals and routing inputs to one of three LoRA experts that decouple object motion from background changes. To support pre-training, we assembled a multi-platform spatiotemporal RS corpus of 8.8 million frames spanning seconds to decades, complemented by 8 million static images. Across eight tasks covering the four families, RingMo-World achieves competitive performance, including a 35.6\% FVD reduction over the strongest baseline on the RS video prediction task. Within the scope stated in the Introduction, the shared WR-Model representations are combined with task-specific heads and adapters, and the two components are trained in stages rather than jointly optimized over all tasks. The reported results therefore characterize a framework-level integration rather than a single model trained end-to-end on all eight tasks.

Several limitations point to directions for future work. The current framework operates on optical imagery and does not yet incorporate SAR or hyperspectral data, both of which are central to Earth observation and would broaden the modalities supported by a more complete RS world model. In addition, the WG-Model is trained purely from data, with no explicit physical priors, which limits the realism of long-horizon predictions for processes governed by known dynamics such as fluid flow and land-cover succession. Incorporating physics-informed constraints into the generative pathway and extending the framework to additional Earth-observation modalities are the focus of our ongoing work.


\bibliographystyle{IEEEtran}
\bibliography{main}

@article{Themeda,
author = {Robert Turnbull  and Damien J. Mannion  and Jessie A. Wells  and Kabir Manandhar Shrestha  and Attila Balogh  and Rebecca K. Runting },
title = {Themeda: Predicting Land Cover Change Using Deep Learning},
journal = {Journal of Remote Sensing},
volume = {5},
number = {},
pages = {0780},
year = {2025},
doi = {10.34133/remotesensing.0780},
URL = {https://spj.science.org/doi/abs/10.34133/remotesensing.0780}
}

@article{Hong2023SpectralGPTSR,
  title={SpectralGPT: Spectral Remote Sensing Foundation Model},
  author={Danfeng Hong and Bing Zhang and Xuyang Li and Yuxuan Li and Chenyu Li and Jing Yao and Naoto Yokoya and Hao Li and Pedram Ghamisi and Xiuping Jia and Antonio J. Plaza and Paolo Gamba and J{\'o}n Atli Benediktsson and Jocelyn Chanussot},
  journal={IEEE Transactions on Pattern Analysis and Machine Intelligence},
  year={2023},
  volume={46},
  pages={5227-5244},
  url={https://api.semanticscholar.org/CorpusID:267628000}
}

@InProceedings{Zhang_2025_ICCV,
    author    = {Zhang, Yingying and Ru, Lixiang and Wu, Kang and Yu, Lei and Liang, Lei and Li, Yansheng and Chen, Jingdong},
    title     = {SkySense V2: A Unified Foundation Model for Multi-modal Remote Sensing},
    booktitle = {Proceedings of the IEEE/CVF International Conference on Computer Vision (ICCV)},
    month     = {October},
    year      = {2025},
    pages     = {9136-9146}
}

@article{wu2025skysenseplusplus,
  author       = {Wu, Kang and Zhang, Yingying and Ru, Lixiang and Dang, Bo and Lao, Jiangwei and Yu, Lei and Luo, Junwei and Zhu, Zifan and Sun, Yue and Zhang, Jiahao and Zhu, Qi and Wang, Jian and Yang, Ming and Chen, Jingdong and Zhang, Yongjun and Li, Yansheng},
  title        = {A semantic‑enhanced multi‑modal remote sensing foundation model for Earth observation},
  journal      = {Nature Machine Intelligence},
  year         = {2025},
  doi          = {10.1038/s42256-025-01078-8},
  url          = {https://doi.org/10.1038/s42256-025-01078-8}
}

@ARTICLE{RingMo-Aerial,
  author={Diao, Wenhui and Yu, Haichen and Kang, Kaiyue and Ling, Tong and Liu, Di and Feng, Yingchao and Bi, Hanbo and Ren, Libo and Li, Xuexue and Mao, Yongqiang and Sun, Xian},
  journal={IEEE Transactions on Pattern Analysis and Machine Intelligence}, 
  title={RingMo-Aerial: An Aerial Remote Sensing Foundation Model With Affine Transformation Contrastive Learning}, 
  year={2025},
  volume={47},
  number={12},
  pages={10900-10913},
  doi={10.1109/TPAMI.2025.3602237}}

@ARTICLE{RingMoE,
  author={Bi, Hanbo and Feng, Yingchao and Tong, Boyuan and Wang, Mengyu and Yu, Haichen and Mao, Yongqiang and Chang, Hao and Diao, Wenhui and Wang, Peijin and Yu, Yue and Peng, Hanyang and Zhang, Yehong and Fu, Kun and Sun, Xian},
  journal={IEEE Transactions on Pattern Analysis and Machine Intelligence}, 
  title={RingMoE: Mixture-of-Modality-Experts Multi-Modal Foundation Models for Universal Remote Sensing Image Interpretation}, 
  year={2026},
  volume={48},
  number={4},
  pages={4388-4405},
  doi={10.1109/TPAMI.2025.3643453}}

@article{assran2023self,
  title={Self-Supervised Learning from Images with a Joint-Embedding Predictive Architecture},
  author={Assran, Mahmoud and Duval, Quentin and Misra, Ishan and Bojanowski, Piotr and Vincent, Pascal and Rabbat, Michael and LeCun, Yann and Ballas, Nicolas},
  journal={arXiv preprint arXiv:2301.08243},
  year={2023}
}

@article{li2020object,
  title={Object detection in optical remote sensing images: A survey and a new benchmark},
  author={Li, Ke and Wan, Gang and Cheng, Gong and Meng, Liqiu and Han, Junwei},
  journal={ISPRS journal of photogrammetry and remote sensing},
  volume={159},
  pages={296--307},
  year={2020},
  publisher={Elsevier}
}

@article{tong2020land,
  title={Land-cover classification with high-resolution remote sensing images using transferable deep models},
  author={Tong, Xin-Yi and Xia, Gui-Song and Lu, Qikai and Shen, Huanfeng and Li, Shengyang and You, Shucheng and Zhang, Liangpei},
  journal={Remote Sensing of Environment},
  volume={237},
  pages={111322},
  year={2020},
  publisher={Elsevier}
}

@inproceedings{waqas2019isaid,
  title={isaid: A large-scale dataset for instance segmentation in aerial images},
  author={Waqas Zamir, Syed and Arora, Aditya and Gupta, Akshita and Khan, Salman and Sun, Guolei and Shahbaz Khan, Fahad and Zhu, Fan and Shao, Ling and Xia, Gui-Song and Bai, Xiang},
  booktitle={Proceedings of the IEEE/CVF conference on computer vision and pattern recognition workshops},
  pages={28--37},
  year={2019}
}

@article{wang2021loveda,
  title={LoveDA: A remote sensing land-cover dataset for domain adaptive semantic segmentation},
  author={Wang, Junjue and Zheng, Zhuo and Ma, Ailong and Lu, Xiaoyan and Zhong, Yanfei},
  journal={arXiv preprint arXiv:2110.08733},
  year={2021}
}

@ARTICLE{10979425,
  author={Xu, Liangyu and Lu, Wanxuan and Hu, Leiyi and Yang, Heming and Jiang, Yi and Liu, Chenglong and Yu, Hongfeng and Deng, Chubo and Sun, Xian and Fu, Kun},
  journal={IEEE Transactions on Geoscience and Remote Sensing}, 
  title={Ringmo-SenseV2: Remote Sensing Foundation Model for Spatiotemporal Prediction Based on Multisource Heterogeneous Time-Series Data}, 
  year={2025},
  volume={63},
  number={},
  pages={1-18},
  doi={10.1109/TGRS.2025.3565203}}

@article{yao2023ringmo,
  title={RingMo-Sense: Remote Sensing Foundation Model for Spatiotemporal Prediction via Spatiotemporal Evolution Disentangling},
  author={Yao, Fanglong and Lu, Wanxuan and Yang, Heming and Xu, Liangyu and Liu, Chenglong and Hu, Leiyi and Yu, Hongfeng and Liu, Nayu and Deng, Chubo and Tang, Deke and others},
  journal={IEEE Transactions on Geoscience and Remote Sensing},
  year={2023},
  publisher={IEEE}
}

@article{liu2024remoteclip,
  title={Remoteclip: A vision language foundation model for remote sensing},
  author={Liu, Fan and Chen, Delong and Guan, Zhangqingyun and Zhou, Xiaocong and Zhu, Jiale and Ye, Qiaolin and Fu, Liyong and Zhou, Jun},
  journal={IEEE Transactions on Geoscience and Remote Sensing},
  year={2024},
  publisher={IEEE}
}

@inproceedings{reed2023scale,
  title={Scale-mae: A scale-aware masked autoencoder for multiscale geospatial representation learning},
  author={Reed, Colorado J and Gupta, Ritwik and Li, Shufan and Brockman, Sarah and Funk, Christopher and Clipp, Brian and Keutzer, Kurt and Candido, Salvatore and Uyttendaele, Matt and Darrell, Trevor},
  booktitle={Proceedings of the IEEE/CVF International Conference on Computer Vision},
  pages={4065--4099},
  year={2023}
}

@article{chen2020improved,
  title={Improved baselines with momentum contrastive learning},
  author={Chen, Xinlei and Fan, Haoqi and Girshick, Ross and He, Kaiming},
  journal={arXiv preprint arXiv:2003.04297},
  year={2020}
}

@inproceedings{he2022masked,
  title={Masked autoencoders are scalable vision learners},
  author={He, Kaiming and Chen, Xinlei and Xie, Saining and Li, Yanghao and Doll{\'a}r, Piotr and Girshick, Ross},
  booktitle={Proceedings of the IEEE/CVF conference on computer vision and pattern recognition},
  pages={16000--16009},
  year={2022}
}

@inproceedings{he2020momentum,
  title={Momentum contrast for unsupervised visual representation learning},
  author={He, Kaiming and Fan, Haoqi and Wu, Yuxin and Xie, Saining and Girshick, Ross},
  booktitle={Proceedings of the IEEE/CVF conference on computer vision and pattern recognition},
  pages={9729--9738},
  year={2020}
}

@article{guo2023skysense,
  title={Skysense: A multi-modal remote sensing foundation model towards universal interpretation for earth observation imagery},
  author={Guo, Xin and Lao, Jiangwei and Dang, Bo and Zhang, Yingying and Yu, Lei and Ru, Lixiang and Zhong, Liheng and Huang, Ziyuan and Wu, Kang and Hu, Dingxiang and others},
  journal={arXiv preprint arXiv:2312.10115},
  year={2023}
}

@article{he2022multi,
  title={Multi-object tracking in satellite videos with graph-based multitask modeling},
  author={He, Qibin and Sun, Xian and Yan, Zhiyuan and Li, Beibei and Fu, Kun},
  journal={IEEE Transactions on Geoscience and Remote Sensing},
  volume={60},
  pages={1--13},
  year={2022},
  publisher={IEEE}
}

@inproceedings{zheng2023image,
  title={Image restoration via uavformer for under-display camera of uav},
  author={Zheng, Zhuoran and Jia, Xiuyi},
  booktitle={2023 IEEE/RSJ International Conference on Intelligent Robots and Systems (IROS)},
  pages={3222--3227},
  year={2023},
  organization={IEEE}
}

@article{jiang2021anti,
  author={Jiang, Nan and Wang, Kuiran and Peng, Xiaoke and Yu, Xuehui and Wang, Qiang and Xing, Junliang and Li, Guorong and Guo, Guodong and Ye, Qixiang and Jiao, Jianbin and Zhao, Jian and Han, Zhenjun},
  journal={IEEE Transactions on Multimedia}, 
  title={Anti-UAV: A Large-Scale Benchmark for Vision-Based UAV Tracking}, 
  year={2023},
  volume={25},
  number={},
  pages={486-500},
  doi={10.1109/TMM.2021.3128047}
  }

@inproceedings{bozcan2020air,
  title={Au-air: A multi-modal unmanned aerial vehicle dataset for low altitude traffic surveillance},
  author={Bozcan, Ilker and Kayacan, Erdal},
  booktitle={2020 IEEE international conference on robotics and automation (ICRA)},
  pages={8504--8510},
  year={2020},
  organization={IEEE}
}

@inproceedings{schroder2018optical,
  title={Optical flow dataset and benchmark for visual crowd analysis},
  author={Schr{\"o}der, Gregory and Senst, Tobias and Bochinski, Erik and Sikora, Thomas},
  booktitle={2018 15th IEEE International Conference on Advanced Video and Signal Based Surveillance (AVSS)},
  pages={1--6},
  year={2018},
  organization={IEEE}
}

@article{ye2022tracker,
  title={Tracker meets night: A transformer enhancer for UAV tracking},
  author={Ye, Junjie and Fu, Changhong and Cao, Ziang and An, Shan and Zheng, Guangze and Li, Bowen},
  journal={IEEE Robotics and Automation Letters},
  volume={7},
  number={2},
  pages={3866--3873},
  year={2022},
  publisher={IEEE}
}

@inproceedings{wen2021detection,
  title={Detection, tracking, and counting meets drones in crowds: A benchmark},
  author={Wen, Longyin and Du, Dawei and Zhu, Pengfei and Hu, Qinghua and Wang, Qilong and Bo, Liefeng and Lyu, Siwei},
  booktitle={Proceedings of the IEEE/CVF conference on computer vision and pattern recognition},
  pages={7808--7817},
  year={2021}
}

@inproceedings{li2017visual,
  title={Visual object tracking for unmanned aerial vehicles: A benchmark and new motion models},
  author={Li, Siyi and Yeung, Dit-Yan},
  booktitle={Proceedings of the AAAI conference on artificial intelligence},
  volume={31},
  number={1},
  year={2017}
}

@article{liu2023robust,
  title={Robust multi-drone multi-target tracking to resolve target occlusion: A benchmark},
  author={Liu, Zhihao and Shang, Yuanyuan and Li, Timing and Chen, Guanlin and Wang, Yu and Hu, Qinghua and Zhu, Pengfei},
  journal={IEEE Transactions on Multimedia},
  volume={25},
  pages={1462--1476},
  year={2023},
  publisher={IEEE}
}

@article{zhu2020multi,
author={Zhu, Pengfei and Zheng, Jiayu and Du, Dawei and Wen, Longyin and Sun, Yiming and Hu, Qinghua},
  journal={IEEE Transactions on Circuits and Systems for Video Technology}, 
  title={Multi-Drone-Based Single Object Tracking With Agent Sharing Network}, 
  year={2021},
  volume={31},
  number={10},
  pages={4058-4070},
  doi={10.1109/TCSVT.2020.3045747}
}

@article{perera2020multiviewpoint,
  title={A multiviewpoint outdoor dataset for human action recognition},
  author={Perera, Asanka G and Law, Yee Wei and Ogunwa, Titilayo T and Chahl, Javaan},
  journal={IEEE Transactions on Human-Machine Systems},
  volume={50},
  number={5},
  pages={405--413},
  year={2020},
  publisher={IEEE}
}

@inproceedings{mandal2020mor,
  title={Mor-uav: A benchmark dataset and baselines for moving object recognition in uav videos},
  author={Mandal, Murari and Kumar, Lav Kush and Vipparthi, Santosh Kumar},
  booktitle={Proceedings of the 28th ACM international conference on multimedia},
  pages={2626--2635},
  year={2020}
}

@inproceedings{liu2024nt,
  title={NT-VOT211: a large-scale benchmark for night-time visual object tracking},
  author={Liu, Yu and Mahmood, Arif and Khan, Muhammad Haris},
  booktitle={Proceedings of the Asian conference on computer vision},
  pages={194--212},
  year={2024}
}

@inproceedings{barekatain2017okutama,
  title={Okutama-action: An aerial view video dataset for concurrent human action detection},
  author={Barekatain, Mohammadamin and Mart{\'\i}, Miquel and Shih, Hsueh-Fu and Murray, Samuel and Nakayama, Kotaro and Matsuo, Yutaka and Prendinger, Helmut},
  booktitle={Proceedings of the IEEE conference on computer vision and pattern recognition workshops},
  pages={2153--2160},
  year={2017}
}

@article{chen2024satellite,
  title={Satellite video single object tracking: A systematic review and an oriented object tracking benchmark},
  author={Chen, Yuzeng and Tang, Yuqi and Xiao, Yi and Yuan, Qiangqiang and Zhang, Yuwei and Liu, Fengqing and He, Jiang and Zhang, Liangpei},
  journal={ISPRS Journal of Photogrammetry and Remote Sensing},
  volume={210},
  pages={212--240},
  year={2024},
  publisher={Elsevier}
}

@article{li2023multitask,
  title={A multitask benchmark dataset for satellite video: Object detection, tracking, and segmentation},
  author={Li, Shengyang and Zhou, Zhuang and Zhao, Manqi and Yang, Jian and Guo, Weilong and Lv, Yixuan and Kou, Longxuan and Wang, Han and Gu, Yanfeng},
  journal={IEEE transactions on geoscience and remote sensing},
  volume={61},
  pages={1--21},
  year={2023},
  publisher={IEEE}
}

@article{zhao2022satsot,
  title={SatSOT: A benchmark dataset for satellite video single object tracking},
  author={Zhao, Manqi and Li, Shengyang and Xuan, Shiyu and Kou, Longxuan and Gong, Shuai and Zhou, Zhuang},
  journal={IEEE Transactions on Geoscience and Remote Sensing},
  volume={60},
  pages={1--11},
  year={2022},
  publisher={IEEE}
}

@article{jin2022futh,
  title={FuTH-Net: Fusing temporal relations and holistic features for aerial video classification},
  author={Jin, Pu and Mou, Lichao and Hua, Yuansheng and Xia, Gui-Song and Zhu, Xiao Xiang},
  journal={IEEE Transactions on Geoscience and Remote Sensing},
  volume={60},
  pages={1--13},
  year={2022},
  publisher={IEEE}
}

@article{hui2020dataset,
  title={A dataset for infrared detection and tracking of dim-small aircraft targets under ground / air background},
  author={Hui, Bingwei and Song, Zhiyong and Fan, Hongqi and Zhong, Ping and Hu, Weidong and Zhang, Xiaofeng and Ling, Jianguo and Su, Hongyan and Jin, Wei and Zhang, Yongjie and Bai, Yaxi},
  journal={China Scientific Data},
  volume={5},
  number={3},
  year={2020},
  doi={10.11922/csdata.2019.0074.zh}
}

@inproceedings{tran2015learning,
  title={Learning spatiotemporal features with 3d convolutional networks},
  author={Tran, Du and Bourdev, Lubomir and Fergus, Rob and Torresani, Lorenzo and Paluri, Manohar},
  booktitle={Proceedings of the IEEE international conference on computer vision},
  pages={4489--4497},
  year={2015}
}

@inproceedings{zhou2018temporal,
  title={Temporal relational reasoning in videos},
  author={Zhou, Bolei and Andonian, Alex and Oliva, Aude and Torralba, Antonio},
  booktitle={Proceedings of the European conference on computer vision (ECCV)},
  pages={803--818},
  year={2018}
}

@inproceedings{feichtenhofer2019slowfast,
  title={Slowfast networks for video recognition},
  author={Feichtenhofer, Christoph and Fan, Haoqi and Malik, Jitendra and He, Kaiming},
  booktitle={Proceedings of the IEEE/CVF international conference on computer vision},
  pages={6202--6211},
  year={2019}
}

@inproceedings{wu2020multigrid,
  title={A multigrid method for efficiently training video models},
  author={Wu, Chao-Yuan and Girshick, Ross and He, Kaiming and Feichtenhofer, Christoph and Krahenbuhl, Philipp},
  booktitle={Proceedings of the IEEE/CVF conference on computer vision and pattern recognition},
  pages={150--159},
  year={2020}
}

@inproceedings{qiu2017learning,
  title={Learning spatio-temporal representation with pseudo-3d residual networks},
  author={Qiu, Zhaofan and Yao, Ting and Mei, Tao},
  booktitle={proceedings of the IEEE International Conference on Computer Vision},
  pages={5534--5542},
  year={2017}
}

@article{li2022deep,
  title={Deep learning-based object tracking in satellite videos: A comprehensive survey with a new dataset},
  author={Li, Yuxuan and Jiao, Licheng and Huang, Zhongjian and Zhang, Xin and Zhang, Ruohan and Song, Xue and Tian, Chenxi and Zhang, Zixiao and Liu, Fang and Yang, Shuyuan and others},
  journal={IEEE Geoscience and Remote Sensing Magazine},
  volume={10},
  number={4},
  pages={181--212},
  year={2022},
  publisher={IEEE}
}

@inproceedings{du2018unmanned,
  title={The unmanned aerial vehicle benchmark: Object detection and tracking},
  author={Du, Dawei and Qi, Yuankai and Yu, Hongyang and Yang, Yifan and Duan, Kaiwen and Li, Guorong and Zhang, Weigang and Huang, Qingming and Tian, Qi},
  booktitle={Proceedings of the European conference on computer vision (ECCV)},
  pages={375--386},
  year={2018}
}

@inproceedings{shu2015joint,
  title={Joint inference of groups, events and human roles in aerial videos},
  author={Shu, Tianmin and Xie, Dan and Rothrock, Brandon and Todorovic, Sinisa and Chun Zhu, Song},
  booktitle={Proceedings of the IEEE conference on computer vision and pattern recognition},
  pages={4576--4584},
  year={2015}
}

@article{vidalmata2020bridging,
  title={Bridging the gap between computational photography and visual recognition},
  author={VidalMata, Rosaura G and Banerjee, Sreya and RichardWebster, Brandon and Albright, Michael and Davalos, Pedro and McCloskey, Scott and Miller, Ben and Tambo, Asong and Ghosh, Sushobhan and Nagesh, Sudarshan and others},
  journal={IEEE Transactions on Pattern Analysis and Machine Intelligence},
  volume={43},
  number={12},
  pages={4272--4290},
  year={2020},
  publisher={IEEE}
}

@article{zhang2022webuav,
  title={WebUAV-3M: A benchmark for unveiling the power of million-scale deep UAV tracking},
  author={Zhang, Chunhui and Huang, Guanjie and Liu, Li and Huang, Shan and Yang, Yinan and Wan, Xiang and Ge, Shiming and Tao, Dacheng},
  journal={IEEE Transactions on Pattern Analysis and Machine Intelligence},
  volume={45},
  number={7},
  pages={9186--9205},
  year={2022},
  publisher={IEEE}
}

@article{chen2018learning,
  title={Learning transferable uav for forest visual perception},
  author={Chen, Lyujie and Wang, Wufan and Zhu, Jihong},
  journal={arXiv preprint arXiv:1806.03626},
  year={2018}
}

@misc{tong2022videomaemaskedautoencodersdataefficient,
      title={VideoMAE: Masked Autoencoders are Data-Efficient Learners for Self-Supervised Video Pre-Training}, 
      author={Zhan Tong and Yibing Song and Jue Wang and Limin Wang},
      year={2022},
      eprint={2203.12602},
      archivePrefix={arXiv},
      primaryClass={cs.CV},
      url={https://arxiv.org/abs/2203.12602}, 
}

@article{cong2022satmae,
  title={Satmae: Pre-training transformers for temporal and multi-spectral satellite imagery},
  author={Cong, Yezhen and Khanna, Samar and Meng, Chenlin and Liu, Patrick and Rozi, Erik and He, Yutong and Burke, Marshall and Lobell, David and Ermon, Stefano},
  journal={Advances in Neural Information Processing Systems},
  volume={35},
  pages={197--211},
  year={2022}
}

@article{Lin2023VILAOP,
  title={VILA: On Pre-training for Visual Language Models},
  author={Ji Lin and Hongxu Yin and Wei Ping and Yao Lu and Pavlo Molchanov and Andrew Tao and Huizi Mao and Jan Kautz and Mohammad Shoeybi and Song Han},
  journal={Proceedings of the IEEE/CVF Conference on Computer Vision and Pattern Recognition},
  year={2023},
  pages={26679-26689},
  url={https://api.semanticscholar.org/CorpusID:266174746}
}

@article{Rafailov2023DirectPO,
  title={Direct Preference Optimization: Your Language Model is Secretly a Reward Model},
  author={Rafael Rafailov and Archit Sharma and Eric Mitchell and Stefano Ermon and Christopher D. Manning and Chelsea Finn},
  journal={ArXiv},
  year={2023},
  volume={abs/2305.18290},
  url={https://api.semanticscholar.org/CorpusID:258959321}
}

@inproceedings{papineni-etal-2002-bleu,
    title = "{B}leu: a Method for Automatic Evaluation of Machine Translation",
    author = "Papineni, Kishore  and
      Roukos, Salim  and
      Ward, Todd  and
      Zhu, Wei-Jing",
    editor = "Isabelle, Pierre  and
      Charniak, Eugene  and
      Lin, Dekang",
    booktitle = "Proceedings of the 40th Annual Meeting of the Association for Computational Linguistics",
    month = jul,
    year = "2002",
    address = "Philadelphia, Pennsylvania, USA",
    publisher = "Association for Computational Linguistics",
    url = "https://aclanthology.org/P02-1040/",
    doi = "10.3115/1073083.1073135",
    pages = "311--318"
}

@article{Vedantam2014CIDErCI,
  title={CIDEr: Consensus-based image description evaluation},
  author={Ramakrishna Vedantam and C. Lawrence Zitnick and Devi Parikh},
  journal={Proceedings of the IEEE/CVF Conference on Computer Vision and Pattern Recognition},
  year={2014},
  pages={4566-4575},
  url={https://api.semanticscholar.org/CorpusID:9026666}
}

@inproceedings{Zhang2023VideoLLaMAAI,
  title={Video-LLaMA: An Instruction-tuned Audio-Visual Language Model for Video Understanding},
  author={Hang Zhang and Xin Li and Lidong Bing},
  booktitle={Conference on Empirical Methods in Natural Language Processing},
  year={2023},
  url={https://api.semanticscholar.org/CorpusID:259075356}
}

@inproceedings{sun2022vssCFFM,
  title     = {Coarse-to-Fine Feature Mining for Video Semantic Segmentation},
  author    = {Sun, Guolei and Liu, Yun and Ding, Henghui and Probst, Thomas and Van Gool, Luc},
  booktitle = {Proceedings of the IEEE/CVF Conference on Computer Vision and Pattern Recognition},
  year      = {2022}
}

@inproceedings{toker2022dynamicearthnet,
  title     = {Dynamicearthnet: Daily multi-spectral satellite dataset for semantic change segmentation},
  author    = {Toker, Aysim and Kondmann, Lukas and Weber, Mark and Eisenberger, Marvin and Camero, Andr{\'e}s and Hu, Jingliang and Hoderlein, Ariadna Pregel and {\c{S}}enaras, {\c{C}}a{\u{g}}lar and Davis, Timothy and Cremers, Daniel and others},
  booktitle = {Proceedings of the IEEE/CVF Conference on Computer Vision and Pattern Recognition},
  pages     = {21158--21167},
  year      = {2022}
}

@article{xia2017aid,
author={Xia, Gui-Song and Hu, Jingwen and Hu, Fan and Shi, Baoguang and Bai, Xiang and Zhong, Yanfei and Zhang, Liangpei and Lu, Xiaoqiang},
  journal={IEEE Transactions on Geoscience and Remote Sensing}, 
  title={AID: A Benchmark Data Set for Performance Evaluation of Aerial Scene Classification}, 
  year={2017},
  volume={55},
  number={7},
  pages={3965-3981},
  doi={10.1109/TGRS.2017.2685945}
}

@article{recon1m,
  title={ReCon1M: A Large-scale Benchmark Dataset for Relation Comprehension in Remote Sensing Imagery},
  author={Sun, Xian and Yan, Qiwei and Deng, Chubo and Liu, Chenglong and Jiang, Yi and Hou, Zhongyan and Lu, Wanxuan and Yao, Fanglong and Liu, Xiaoyu and Hao, Lingxiang and others},
  journal={arXiv preprint arXiv:2406.06028},
  year={2024}
}

@inproceedings{squat,
  title={Devil's on the edges: Selective quad attention for scene graph generation},
  author={Jung, Deunsol and Kim, Sanghyun and Kim, Won Hwa and Cho, Minsu},
  booktitle={Proceedings of the IEEE/CVF Conference on Computer Vision and Pattern Recognition},
  pages={18664--18674},
  year={2023}
}

@inproceedings{imp,
  title={Scene graph generation by iterative message passing},
  author={Xu, Danfei and Zhu, Yuke and Choy, Christopher B and Fei-Fei, Li},
  booktitle={Proceedings of the IEEE conference on computer vision and pattern recognition},
  pages={3097--3106},
  year={2017}
}

@inproceedings{motifs,
  title={Neural motifs: Scene graph parsing with global context},
  author={Zellers, Rowan and Yatskar, Mark and Thomson, Sam and Choi, Yejin},
  booktitle={Proceedings of the IEEE conference on computer vision and pattern recognition},
  pages={5831--5840},
  year={2018}
}

@inproceedings{pe,
  title={Prototype-based embedding network for scene graph generation},
  author={Zheng, Chaofan and Lyu, Xinyu and Gao, Lianli and Dai, Bo and Song, Jingkuan},
  booktitle={Proceedings of the IEEE/CVF Conference on Computer Vision and Pattern Recognition},
  pages={22783--22792},
  year={2023}
}

@article{openai2024creating,
  title={Creating video from text},
  author={OpenAI},
  journal={OpenAI Blog},
  year={2024}
}

@article{ha2018world,
  title={World models},
  author={Ha, David and Schmidhuber, J{\"u}rgen},
  journal={arXiv preprint arXiv:1803.10122},
  year={2018}
}

@misc{lecun2022path,
  title={A path towards autonomous machine intelligence version 0.9. 2, 2022-06-27},
  author={LeCun, Yann},
  journal={Open Review},
  volume={62},
  number={1},
  pages={1--62},
  year={2022}
}

@article{shi2015convolutional,
  title={Convolutional LSTM network: A machine learning approach for precipitation nowcasting},
  author={Shi, Xingjian and Chen, Zhourong and Wang, Hao and Yeung, Dit-Yan and Wong, Wai-Kin and Woo, Wang-chun},
  journal={Advances in neural information processing systems},
  volume={28},
  year={2015}
}

@article{sun2022ringmo,
  title={RingMo: A Remote Sensing Foundation Model With Masked Image Modeling},
  author={Xian Sun and Peijin Wang and Wanxuan Lu and Zicong Zhu and Xiaonan Lu and Qi He and Junxi Li and Xuee Rong and Zhujun Yang and Hao Chang and Qinglin He and Guang Yang and Ruiping Wang and Jiwen Lu and Kun Fu},
  journal={IEEE Transactions on Geoscience and Remote Sensing},
  year={2023},
  volume={61},
  pages={1-22},
  doi={10.1109/TGRS.2022.3194732}
}

@inproceedings{requena2021earthnet2021,
  title={EarthNet2021: A large-scale dataset and challenge for Earth surface forecasting as a guided video prediction task.},
  author={Requena-Mesa, Christian and Benson, Vitus and Reichstein, Markus and Runge, Jakob and Denzler, Joachim},
  booktitle={Proceedings of the IEEE/CVF Conference on Computer Vision and Pattern Recognition},
  pages={1132--1142},
  year={2021}
}

@inproceedings{ayush2021geography,
  title={Geography-aware self-supervised learning},
  author={Ayush, Kumar and Uzkent, Burak and Meng, Chenlin and Tanmay, Kumar and Burke, Marshall and Lobell, David and Ermon, Stefano},
  booktitle={Proceedings of the IEEE/CVF International Conference on Computer Vision},
  pages={10181--10190},
  year={2021}
}

@inproceedings{manas2021seasonal,
  title={Seasonal contrast: Unsupervised pre-training from uncurated remote sensing data},
  author={Manas, Oscar and Lacoste, Alexandre and Gir{\'o}-i-Nieto, Xavier and Vazquez, David and Rodriguez, Pau},
  booktitle={Proceedings of the IEEE/CVF International Conference on Computer Vision},
  pages={9414--9423},
  year={2021}
}

@article{wang2022advancing,
  title={Advancing plain vision transformer toward remote sensing foundation model},
  author={Wang, Di and Zhang, Qiming and Xu, Yufei and Zhang, Jing and Du, Bo and Tao, Dacheng and Zhang, Liangpei},
  journal={IEEE Transactions on Geoscience and Remote Sensing},
  volume={61},
  pages={1--15},
  year={2022},
  publisher={IEEE}
}

@article{mou2020era,
  title={Era: A data set and deep learning benchmark for event recognition in aerial videos [software and data sets]},
  author={Mou, Lichao and Hua, Yuansheng and Jin, Pu and Zhu, Xiao Xiang},
  journal={IEEE Geoscience and Remote Sensing Magazine},
  volume={8},
  number={4},
  pages={125--133},
  year={2020},
  publisher={IEEE}
}

@article{lyu2020uavid,
  title={UAVid: A semantic segmentation dataset for UAV imagery},
  author={Lyu, Ye and Vosselman, George and Xia, Gui-Song and Yilmaz, Alper and Yang, Michael Ying},
  journal={ISPRS journal of photogrammetry and remote sensing},
  volume={165},
  pages={108--119},
  year={2020},
  publisher={Elsevier}
}

@inproceedings{mueller2016benchmark,
  title={A benchmark and simulator for uav tracking},
  author={Mueller, Matthias and Smith, Neil and Ghanem, Bernard},
  booktitle={Computer Vision--ECCV 2016: 14th European Conference, Amsterdam, The Netherlands, October 11--14, 2016, Proceedings, Part I 14},
  pages={445--461},
  year={2016},
  organization={Springer}
}

@inproceedings{varga2022seadronessee,
title={Seadronessee: A maritime benchmark for detecting humans in open water},
author={Varga, Leon Amadeus and Kiefer, Benjamin and Messmer, Martin and Zell, Andreas},
booktitle={Proceedings of the IEEE/CVF Winter Conference on Applications of Computer Vision},
pages={3686--3696},
year={2022} }

@article{zhang2024urban,
  title={Urban core greening balances browning in urban expansion areas in China during recent decades},
  author={Zhang, Xiaoxin and Brandt, Martin and Tong, Xiaoye and Tong, Xiaowei and Zhang, Wenmin and Fensholt, Rasmus},
  journal={Journal of Remote Sensing},
  volume={4},
  pages={0112},
  year={2024},
  publisher={AAAS}
}

@ARTICLE{9795251,
  author={Gao, Yue and Feng, Yifan and Ji, Shuyi and Ji, Rongrong},
  journal={IEEE Transactions on Pattern Analysis and Machine Intelligence}, 
  title={HGNN+: General Hypergraph Neural Networks}, 
  year={2023},
  volume={45},
  number={3},
  pages={3181-3199},
  doi={10.1109/TPAMI.2022.3182052}}

@inproceedings{gao2022simvp,
  title={Simvp: Simpler yet better video prediction},
  author={Gao, Zhangyang and Tan, Cheng and Wu, Lirong and Li, Stan Z},
  booktitle={Proceedings of the IEEE/CVF Conference on Computer Vision and Pattern Recognition},
  pages={3170--3180},
  year={2022}
}

@inproceedings{8953605,
  author    = {Wang, Yunbo and Zhang, Jianjin and Zhu, Hongyu and Long, Mingsheng and Wang, Jianmin and Yu, Philip S.},
  title     = {Memory in Memory: A Predictive Neural Network for Learning Higher-Order Non-Stationarity From Spatiotemporal Dynamics},
  booktitle = {Proceedings of the IEEE/CVF Conference on Computer Vision and Pattern Recognition (CVPR)},
  year      = {2019},
  pages     = {9154--9162}
}

@article{DBLP:journals/corr/abs-2003-01460,
  author       = {Vincent Le Guen and
                  Nicolas Thome},
  title        = {Disentangling Physical Dynamics from Unknown Factors for Unsupervised
                  Video Prediction},
  journal      = {CoRR},
  volume       = {abs/2003.01460},
  year         = {2020},
  url          = {https://arxiv.org/abs/2003.01460},
  eprinttype    = {arXiv},
  eprint       = {2003.01460},
  bibsource    = {dblp computer science bibliography, https://dblp.org}
}

@article{wang2022unetformer,
  title={UNetFormer: A UNet-like transformer for efficient semantic segmentation of remote sensing urban scene imagery},
  author={Wang, Libo and Li, Rui and Zhang, Ce and Fang, Shenghui and Duan, Chenxi and Meng, Xiaoliang and Atkinson, Peter M},
  journal={ISPRS Journal of Photogrammetry and Remote Sensing},
  volume={190},
  pages={196--214},
  year={2022},
  publisher={Elsevier}
}

@article{goodfellow2014generative,
  title={Generative adversarial nets},
  author={Goodfellow, Ian and Pouget-Abadie, Jean and Mirza, Mehdi and Xu, Bing and Warde-Farley, David and Ozair, Sherjil and Courville, Aaron and Bengio, Yoshua},
  journal={Advances in neural information processing systems},
  volume={27},
  year={2014}
}

@article{kingma2013auto,
  title={Auto-encoding variational bayes},
  author={Kingma, Diederik P},
  journal={arXiv preprint arXiv:1312.6114},
  year={2013}
}

@inproceedings{van2016pixel,
  title={Pixel recurrent neural networks},
  author={Van Den Oord, A{\"a}ron and Kalchbrenner, Nal and Kavukcuoglu, Koray},
  booktitle={International conference on machine learning},
  pages={1747--1756},
  year={2016},
  organization={PMLR}
}

@article{ho2020denoising,
  title={Denoising diffusion probabilistic models},
  author={Ho, Jonathan and Jain, Ajay and Abbeel, Pieter},
  journal={Advances in neural information processing systems},
  volume={33},
  pages={6840--6851},
  year={2020}
}

@article{khanna2023diffusionsat,
  title={Diffusionsat: A generative foundation model for satellite imagery},
  author={Khanna, Samar and Liu, Patrick and Zhou, Linqi and Meng, Chenlin and Rombach, Robin and Burke, Marshall and Lobell, David and Ermon, Stefano},
  journal={arXiv preprint arXiv:2312.03606},
  year={2023}
}

@article{yuan2023efficient,
  title={Efficient and controllable remote sensing fake sample generation based on diffusion model},
  author={Yuan, Zhiqiang and Hao, Chongyang and Zhou, Ruixue and Chen, Jialiang and Yu, Miao and Zhang, Wenkai and Wang, Hongqi and Sun, Xian},
  journal={IEEE Transactions on Geoscience and Remote Sensing},
  volume={61},
  pages={1--12},
  year={2023},
  publisher={IEEE}
}

@article{yu2024metaearth,
  title={MetaEarth: A Generative Foundation Model for Global-Scale Remote Sensing Image Generation},
  author={Yu, Zhiping and Liu, Chenyang and Liu, Liqin and Shi, Zhenwei and Zou, Zhengxia},
  journal={arXiv preprint arXiv:2405.13570},
  year={2024}
}

@article{liu2025text2earth,
 author={Liu, Chenyang and Chen, Keyan and Zhao, Rui and Zou, Zhengxia and Shi, Zhenwei},
  journal={IEEE Geoscience and Remote Sensing Magazine}, 
  title={Text2Earth: Unlocking text-driven remote sensing image generation with a global-scale dataset and a foundation model}, 
  year={2025},
  volume={13},
  number={3},
  pages={238-259},
  doi={10.1109/MGRS.2025.3560455}}

@inproceedings{chen2024internvl,
  title={Internvl: Scaling up vision foundation models and aligning for generic visual-linguistic tasks},
  author={Chen, Zhe and Wu, Jiannan and Wang, Wenhai and Su, Weijie and Chen, Guo and Xing, Sen and Zhong, Muyan and Zhang, Qinglong and Zhu, Xizhou and Lu, Lewei and others},
  booktitle={Proceedings of the IEEE/CVF Conference on Computer Vision and Pattern Recognition},
  pages={24185--24198},
  year={2024}
}

@article{yang2024cogvideox,
  title={Cogvideox: Text-to-video diffusion models with an expert transformer},
  author={Yang, Zhuoyi and Teng, Jiayan and Zheng, Wendi and Ding, Ming and Huang, Shiyu and Xu, Jiazheng and Yang, Yuanming and Hong, Wenyi and Zhang, Xiaohan and Feng, Guanyu and others},
  journal={arXiv preprint arXiv:2408.06072},
  year={2024}
}

@article{hu2023gaia,
  title={Gaia-1: A generative world model for autonomous driving},
  author={Hu, Anthony and Russell, Lloyd and Yeo, Hudson and Murez, Zak and Fedoseev, George and Kendall, Alex and Shotton, Jamie and Corrado, Gianluca},
  journal={arXiv preprint arXiv:2309.17080},
  year={2023}
}

@inproceedings{wu2023daydreamer,
  title={Daydreamer: World models for physical robot learning},
  author={Wu, Philipp and Escontrela, Alejandro and Hafner, Danijar and Abbeel, Pieter and Goldberg, Ken},
  booktitle={Conference on robot learning},
  pages={2226--2240},
  year={2023},
  organization={PMLR}
}

@article{zheng2026digital,
  title={From Digital Twins to World Models: Opportunities, Challenges, and Applications for Mobile Edge General Intelligence},
  author={Zheng, Jie and Niyato, Dusit and Zhao, Changyuan and Kang, Jiawen and Wang, Jiacheng},
  journal={arXiv preprint arXiv:2603.17420},
  year={2026}
}

@inproceedings{wang2024drivedreamer,
  title={Drivedreamer: Towards real-world-drive world models for autonomous driving},
  author={Wang, Xiaofeng and Zhu, Zheng and Huang, Guan and Chen, Xinze and Zhu, Jiagang and Lu, Jiwen},
  booktitle={European conference on computer vision},
  pages={55--72},
  year={2024},
  organization={Springer}
}

@inproceedings{bruce2024genie,
  title={Genie: Generative interactive environments},
  author={Bruce, Jake and Dennis, Michael D and Edwards, Ashley and Parker-Holder, Jack and Shi, Yuge and Hughes, Edward and Lai, Matthew and Mavalankar, Aditi and Steigerwald, Richie and Apps, Chris and others},
  booktitle={Forty-first International Conference on Machine Learning},
  year={2024}
}

@INPROCEEDINGS{2017Quo,
  author={Carreira, João and Zisserman, Andrew},
  booktitle={Proceedings of the IEEE/CVF Conference on Computer Vision and Pattern Recognition}, 
  title={Quo Vadis, Action Recognition? A New Model and the Kinetics Dataset}, 
  year={2017},
  volume={},
  number={},
  pages={4724-4733},
  doi={10.1109/CVPR.2017.502}
}

@article{kuckreja2023geochat,
      title={GeoChat: Grounded Large Vision-Language Model for Remote Sensing},
      author={Kuckreja, Kartik and Danish, Muhammad S. and Naseer, Muzammal and Das, Abhijit and Khan, Salman and Khan, Fahad S.},
      journal={The IEEE/CVF Conference on Computer Vision and Pattern Recognition},
      year={2024}
}

@misc{bertasius2021spacetimeattentionneedvideo,
      title={Is Space-Time Attention All You Need for Video Understanding?}, 
      author={Gedas Bertasius and Heng Wang and Lorenzo Torresani},
      year={2021},
      eprint={2102.05095},
      archivePrefix={arXiv},
      primaryClass={cs.CV},
      url={https://arxiv.org/abs/2102.05095}, 
}

@inproceedings{zhang2023extracting,
  title={Extracting motion and appearance via inter-frame attention for efficient video frame interpolation},
  author={Zhang, Guozhen and Zhu, Yuhan and Wang, Haonan and Chen, Youxin and Wu, Gangshan and Wang, Limin},
  booktitle={Proceedings of the IEEE/CVF Conference on Computer Vision and Pattern Recognition},
  pages={5682--5692},
  year={2023}
}

@article{HU2025272,
title = {RSGPT: A remote sensing vision language model and benchmark},
journal = {ISPRS Journal of Photogrammetry and Remote Sensing},
volume = {224},
pages = {272-286},
year = {2025},
issn = {0924-2716},
doi = {https://doi.org/10.1016/j.isprsjprs.2025.03.028},
url = {https://www.sciencedirect.com/science/article/pii/S0924271625001352},
author = {Yuan Hu and Jianlong Yuan and Congcong Wen and Xiaonan Lu and Yu Liu and Xiang Li},
}

@article{wang2024generative,
  title={Generative inbetweening: Adapting image-to-video models for keyframe interpolation},
  author={Wang, Xiaojuan and Zhou, Boyang and Curless, Brian and Kemelmacher-Shlizerman, Ira and Holynski, Aleksander and Seitz, Steven M},
  journal={arXiv preprint arXiv:2408.15239},
  year={2024}
}

@inproceedings{huang2022real,
  title={Real-time intermediate flow estimation for video frame interpolation},
  author={Huang, Zhewei and Zhang, Tianyuan and Heng, Wen and Shi, Boxin and Zhou, Shuchang},
  booktitle={European Conference on Computer Vision},
  pages={624--642},
  year={2022},
  organization={Springer}
}

@inproceedings{li2023amt,
  title={Amt: All-pairs multi-field transforms for efficient frame interpolation},
  author={Li, Zhen and Zhu, Zuo-Liang and Han, Ling-Hao and Hou, Qibin and Guo, Chun-Le and Cheng, Ming-Ming},
  booktitle={Proceedings of the IEEE/CVF Conference on Computer Vision and Pattern Recognition},
  pages={9801--9810},
  year={2023}
}

@inproceedings{kong2022ifrnet,
  title={Ifrnet: Intermediate feature refine network for efficient frame interpolation},
  author={Kong, Lingtong and Jiang, Boyuan and Luo, Donghao and Chu, Wenqing and Huang, Xiaoming and Tai, Ying and Wang, Chengjie and Yang, Jie},
  booktitle={Proceedings of the IEEE/CVF Conference on Computer Vision and Pattern Recognition},
  pages={1959--1968},
  year={2022}
}

@inproceedings{he2016deep,
  title={Deep residual learning for image recognition},
  author={He, Kaiming and Zhang, Xiangyu and Ren, Shaoqing and Sun, Jian},
  booktitle={Proceedings of the IEEE conference on computer vision and pattern recognition},
  pages={770--778},
  year={2016}
}

@inproceedings{huang2017densely,
  title={Densely connected convolutional networks},
  author={Huang, Gao and Liu, Zhuang and Van Der Maaten, Laurens and Weinberger, Kilian Q},
  booktitle={Proceedings of the IEEE conference on computer vision and pattern recognition},
  pages={4700--4708},
  year={2017}
}

\end{document}